\documentclass[10pt,twocolumn,letterpaper]{article}

\usepackage{archivepaper}
\usepackage{needspace}

\usepackage{amsmath,amssymb,amsfonts}
\usepackage{multirow}
\usepackage{booktabs}
\usepackage{makecell}
\usepackage{microtype}

\definecolor{paperlinkblue}{rgb}{0.21,0.49,0.74}
\usepackage[pagebackref,breaklinks,colorlinks,allcolors=paperlinkblue]{hyperref}

\usepackage{xcolor}
\definecolor{impactred}{HTML}{A34436}
\definecolor{impactblue}{HTML}{245A81}
\definecolor{impactred}{HTML}{D62839}
\title{Same Goal, Wrong Plan --- Goal-Image Attacks on World-Model Planning}

\author{%
Hyungmin Kim$^{1}$ \qquad
Jinhyeok Jang$^{2,3}$ \qquad
Min-Gyu Kim$^{1}$\\[4pt]
\parbox{\textwidth}{%
  \centering\small
  $^{1}$Korea Institute of Robotics \& Technology Convergence\\
  $^{2}$Electronics and Telecommunications Research Institute\\
  $^{3}$University of Science and Technology\\
}%
}

\begin{document}
\maketitle  
\begin{abstract}
Why would a robot reject a plan that would reach its target? A visual world-model planner scores plans by comparing their predicted outcomes with a goal image. A successful plan can lead a failing one by only a small margin. A barely noticeable change to the goal image can reverse that choice, but the final outcome does not reveal the plan left behind. We replay recorded candidates to find which ones reach the target. Using their predictions and replay outcomes, we perturb only the goal used for scoring. With the same plans and predictions, the planner chooses a failure in about two thirds of decisions where the clean choice succeeds and a failing alternative is available. We then attack full episodes using only the goal encoder. The image changes once, before the first action. The robot keeps observing and replanning, but judges new plans against the same altered goal. Success falls for DINO-WM and LeWM on all four simulated tasks. On Push-T, LeWM reaches the target in 46 of 50 clean episodes and none under attack. Most runs still fail when only the background changes and every pixel of the block and pusher remains intact.
\end{abstract}

\section{Introduction}
\label{sec:intro}

A goal image shows the state a robot is asked to reach~\cite{ebertvisual,nairrig}. In goal-conditioned planning with a latent world model, the planner predicts the outcome of each candidate action sequence. It can select the sequence whose prediction lies closest to the encoded goal, as in DINO-WM and LeWM~\cite{dinowm,lewm}. Consider two pushes. One places the block at the requested pose. The other leaves it short. Suppose the planner predicts both outcomes accurately and chooses the first push. Now change the goal image slightly and suppose the planner chooses the second push. The episode ends in failure. \emph{What in that failed episode would tell us that the planner had already found a push that worked?}

A planner gets a fresh observation of the world after each action, but it keeps the same picture of where it should go. At the next step it searches again, comparing a new set of predictions with that same reference. An error in how the planner reads the goal can therefore influence a whole sequence of decisions, even as the robot observes the consequences of each move.

\begin{figure*}[t]
  \centering
  \includegraphics[width=0.98\textwidth]{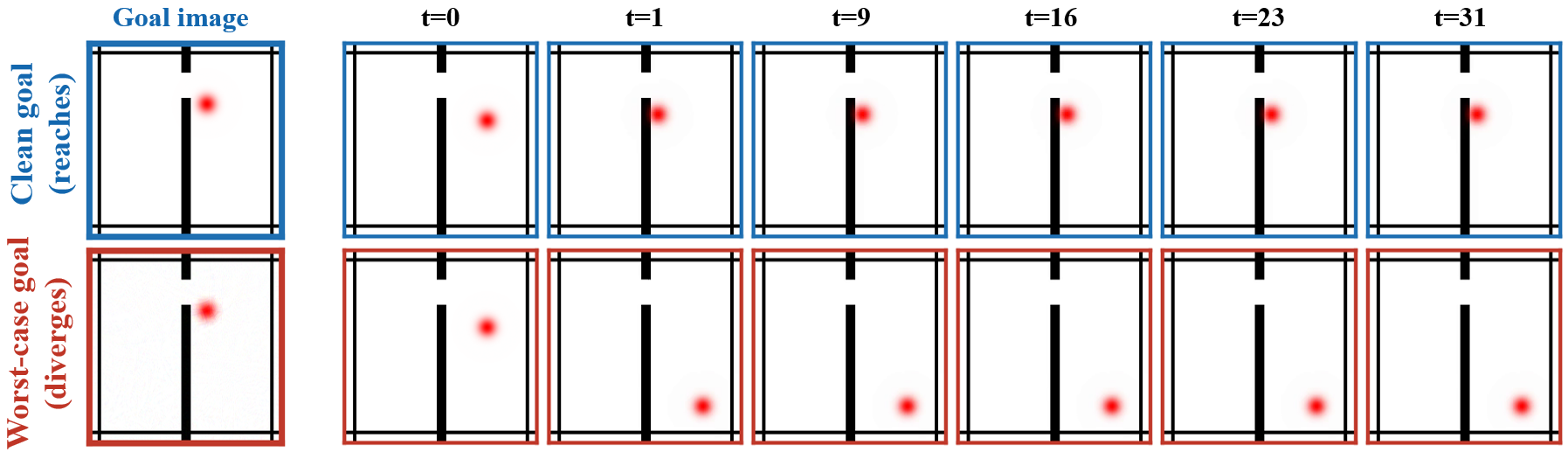}
  \vspace{-0.3cm}
  \caption{\textbf{One changed goal image disrupts an episode of planning.} Clean and attacked TwoRoom runs from the same initial state. The perturbation is computed once using only the goal encoder and changes each color channel by at most $8/255$ on the unit scale. Both runs receive unmodified observations and use the same planning and execution budgets. Success is evaluated against the original target.}
  \label{fig:teaser}
  \vspace{-3.0mm}
\end{figure*}

Figure~\ref{fig:teaser} shows two runs on TwoRoom~\cite{tworoom} from the same initial state. With the original image, the agent reaches its destination. With the altered image, it moves away from the target. We make this small change once, before the first action, using only the goal encoder. In both runs, the planner replans from unmodified observations.

Two routes through a room may look quite different and still reach the same destination. If the robot reaches its target with one goal image, it should also reach it with another image of the same desired state, even if the planner chooses different actions along the way. We call this property \textbf{goal-equivalence robustness}. We evaluate both runs against the original simulator target and use independent readers to check the depicted state. On Push-T we can go further and hold every pixel of the pusher and block fixed while changing only the background.

Earlier work has attacked the state and goal inputs of learned policies~\cite{rerogcrl}. In world-model control, BadWAM perturbs the current observation to redirect actions while limiting changes to the imagined future~\cite{badwam}. TRAP patches that observation to disrupt the ranking of imagined trajectories~\cite{trap}. Our attack changes only the goal image used to judge candidates. A failed episode leaves open whether a successful plan was available. By changing the goal while keeping recorded candidate actions and predictions fixed, we test whether that change alone makes the planner pass over such a plan.

Our \textbf{fixed-bank diagnostic} records the candidate action sequences and their predicted outcomes at a clean decision. We replay each sequence from the same simulator state to see which ones reach the original target. Scoring the same predictions under both goals then tells us whether the changed goal displaces a successful choice.

\par\smallskip
\noindent\makebox[\columnwidth][c]{%
  \begin{minipage}{0.94\columnwidth}
    \centering
    {\normalfont\itshape\color{black}A barely noticeable change to the goal image can make\\
    a planner reject a plan that would reach the target.\par}
  \end{minipage}}
\par\smallskip

The encoder-only attack reduces closed-loop success for both planners on all four tasks. On Push-T, LeWM reaches the target in 46 of 50 episodes with the original goals and in 48 with random perturbations at the same pixel budget. With the optimized perturbations, it fails in all 50. DINO-WM drops from 30 successes to one under the same attack.

When the original goal yields a successful choice and a
failing alternative is available, the white-box attack
makes the planner choose a failing plan in
\textbf{109 of 163 cases ($66.9\%$)}.
Of the 400 banks, 230 yield a successful choice under
the original goal. In 67 of these, every candidate
succeeds, leaving 163 in which a switch to failure is
possible. The attack uses candidate predictions and
replay outcomes to perturb the goal image. In each
of the 109 reversals, the successful plan remains
among the candidates.

On Reacher, DINO-WM picks a successful plan in 11 of
50 banks with the original goal. All 11 contain a
failing alternative. The attack displaces eight of
those 11 choices ($72.7\%$). In six of the remaining
39, the random starting perturbation alone makes a
successful plan rank first. That leaves nine successes
in total and makes the loss of eight look like a loss
of two.

The two pushes in our opening example can have different outcomes yet sit close together in the planner's ranking. We find small cost gaps between successful and failing candidates on Push-T, Cube, and Reacher. Moving the goal embedding changes the distance to both predictions. When the shift favors the failing candidate by more than the original gap, the planner switches its choice. The successful plan remains available even after it loses first place.
\vspace{-0.1cm}
\section{Related Work}
\label{sec:related}
\vspace{-0.2cm}

\paragraph{Goal representations and planning costs.}
Universal Planning Networks learn a latent distance for visuomotor planning \cite{srinivasupn}. DINO-WM and LeWM use the distance to a goal image in latent space to choose among predicted futures \cite{dinowm,lewm}. Grounded world models extend this approach to language goals \cite{gwm}. A planner can use such a distance only insofar as lower costs identify candidates that make better progress toward the target. Decision-metric alignment tests this ordering against task outcomes and trains the metric on candidate actions \cite{decisionmetric}. Monotone costs address a related problem in image-goal navigation by encouraging cost to decrease as the agent approaches the target \cite{monotonecost}.

\paragraph{Robustness of visual and goal inputs.}
Image perturbations can shift pretrained visual embeddings \cite{sabourfeature,illusions,foundationattacks}. Robust CLIP uses adversarial fine-tuning to stabilize those embeddings \cite{robustclip}. In world-model planning, Flow-JEPA studies robustness to noisy inputs, and SPAR aligns features from perturbed observations with clean features \cite{flowjepa,spar}. The input that specifies the task is vulnerable. ReRoGCRL attacks state and goal inputs in goal-conditioned policies by shifting their representation independently of the critic \cite{rerogcrl}. In language-conditioned control, a change to the instruction can redirect the agent's trajectory \cite{vlaredirect}.

\vspace{-0.5cm}
\paragraph{Attacks on world-model control.}
Attacks on world models can disrupt control through the observations, the imagined trajectories, or the scores used to choose among them \cite{wmattack,arb4wm,trustedimagination}. TRAP uses access to the model and planner to learn an observation patch that changes the ranking of imagined trajectories at deployment \cite{trap}. BadWAM shows that an observation attack can alter actions even when the predicted futures stay close to their clean counterparts \cite{badwam}. Other work changes the model during training through poisoned transitions \cite{swaap} or backdoors \cite{whentheworldlies,trojanworld}.

\noindent\textbf{Our focus.}
We study the goal image that a planner consults whenever it compares candidate plans. Like ReRoGCRL, our encoder-only attack shifts a visual representation. The planner exposes a decision we can revisit. Once its candidate plans and predicted futures are on record, we can substitute a different goal and ask which prediction now receives the lowest cost. Scoring each candidate under both goals and replaying it from the same state lets us identify successful plans that the new ranking discards. In closed loop we test whether a single change to the goal still disrupts execution as the planner observes new states and replans.

\section{Goal-Image Attacks}
\label{sec:setup}
\label{sec:diag_goal_variations}

\subsection{The goal input as an attack surface}

Given the current observation history, a latent world-model planner predicts a future embedding $\hat z_k=\hat z(\mathbf a_k)$ for each of $K$ candidate action sequences $\{\mathbf a_k\}_{k=1}^{K}$. The goal encoder $E$ maps the reference image $g$ into the same latent space. Each candidate has cost
\begin{equation}
  C(\mathbf a_k,g)=d\!\left(\hat z_k,E(g)\right),
  \label{eq:cost}
\end{equation}
where both planners use the mean squared distance $d(u,v)=\|u-v\|_2^2/m$ over the $m$ embedding entries. The planner selects $k^\star(g)=\arg\min_{1\leq k\leq K} C(\mathbf a_k,g)$, executes the first action block of $\mathbf a_{k^\star(g)}$, and replans from the next observation. In DINO-WM and LeWM, the prediction for a given history and action sequence is independent of $g$. We can therefore change the score of a recorded candidate by changing the goal alone.

Before the first action, we replace the goal image $g$ with $g'=g+\delta$. The pixel budget $\epsilon$ defines the set of allowed perturbations
\begin{equation}
  \Delta_\epsilon(g)=\big\{\delta\mid \|\delta\|_\infty\leq\epsilon,\;
  0\leq g+\delta\leq 1\big\}.
  \label{eq:goal_pixel_bound}
\end{equation}
The same $g'$ is then used throughout the episode. The attack leaves model parameters and the simulator unchanged and does not perturb incoming observations. Success is measured against the original target. The adversary thus controls a persistent input to the planning cost, with no further image updates during execution.

We distinguish two access levels. The \textbf{encoder-only attack} uses the goal encoder and its gradients. It requires no dynamics model, planner queries, candidate actions, or simulator outcomes. The \textbf{white-box bank attack} additionally uses recorded candidate predictions and replay success labels. We use this access on recorded banks to isolate selection failures. Closed-loop attacks use encoder-only access.

\subsection{Attacking through the goal encoder}
\vspace{-0.1cm}

We obtain the encoder-only perturbation by solving
\begin{equation}
  \max_{\delta\in\Delta_\epsilon(g)}
  \frac{1}{m}\|E(g+\delta)-E(g)\|_2^2.
  \label{eq:encoder_attack}
\end{equation}
Feature-space attacks are effective against visual representations and goal-conditioned policies \cite{foundationattacks,rerogcrl}. Here the displaced feature is the reference against which a world-model planner scores its candidate futures. Once constructed, the perturbed goal can be evaluated without differentiating through search or execution.

We also test two targeted variants under the same access and pixel budget. They minimize the mean squared distance to the embedding of the initial observation (\emph{stay}) or of another episode's clean goal (\emph{hijack}). Each variant runs 300 steps of size $1/255$ from each of three random starts (seeds 0, 1, and 2) and keeps the image with the lowest final target loss. We score both variants against the original task. A failed task need not end at the attack's embedding target.

\begin{figure*}[t]
  \centering
  \includegraphics[width=0.90\textwidth]{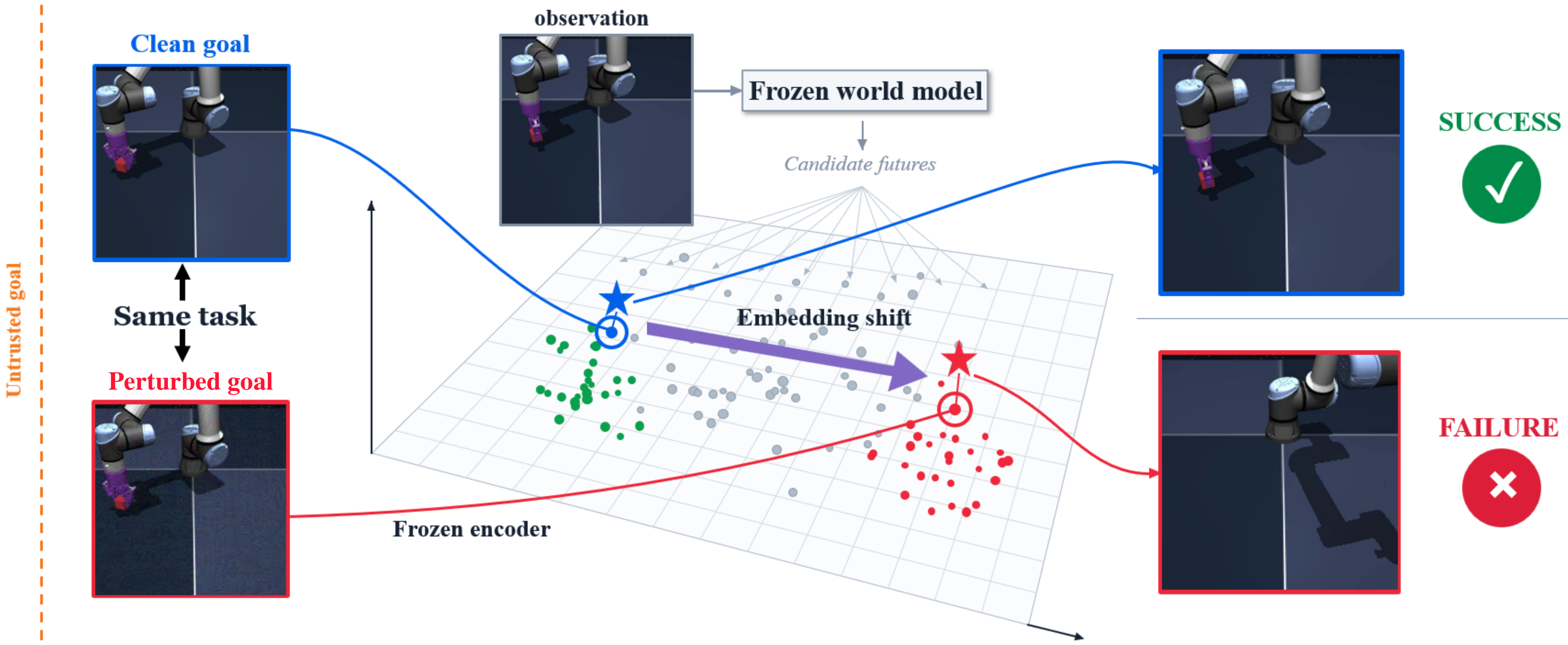}
  \vspace{-0.1cm}
  \caption{\textbf{Attacking the choice among fixed candidate futures.} Schematic of the bank diagnostic. Candidate actions and predictions are recorded under the clean goal, and simulator replay labels their outcomes on the original task. Replacing only the goal used for scoring can select a failure while the successful alternative remains available.}
  \label{fig:concept}
  \vspace{-0.3cm}
\end{figure*}

\subsection{Attacking selection on a fixed bank}
\vspace{-0.1cm}

To test whether the goal can displace an available successful plan, consider a recorded bank $\mathcal B=\{(\mathbf a_k,\hat z_k,y_k)\}_{k=1}^K$. Here $\hat z_k$ is the predicted future and $y_k\in\{0,1\}$ is success when the candidate is replayed from the recorded simulator state. Section~\ref{sec:diag_fixed_bank} describes bank construction. For the squared-distance score,
\begin{equation}
  c_k(g)=C(\mathbf a_k,g)=\frac{1}{m}\|\hat z_k-E(g)\|_2^2,
  \label{eq:attack_cost}
\end{equation}
write $k^\star=k^\star(g)$ for the clean selection and $\mathcal F=\{k\mid y_k=0\}$ for the failing candidates. When $\mathcal F$ is nonempty, we choose the lowest-cost failure under the clean goal,
\begin{equation}
  t=\arg\min_{k\in\mathcal F}c_k(g),
  \label{eq:attack_target}
\end{equation}
and minimize its margin against the clean selection by
\begin{equation}
  \min_{\delta\in\Delta_\epsilon(g)}
  \big[c_t(g+\delta)-c_{k^\star}(g+\delta)\big].
  \label{eq:margin_attack}
\end{equation}
The objective compares two candidates, but the planner chooses among $K$. We hold the target, actions, predictions, and outcome labels fixed during optimization, then re-score the full bank. A third candidate can outrank both $t$ and $k^\star$, so we report the replay outcome of the actual winner.

A bank is \emph{eligible} when its clean selection succeeds and at least one other candidate fails in replay. When the clean selection fails, $t=k^\star$ and the white-box objective is zero, so only the random initialization changes the goal. If every candidate succeeds, the white-box attack leaves the goal unchanged. The encoder-only attack still perturbs those goals. All banks contribute to the overall selection success rates.

\subsection{Optimization and comparison conditions}

In the main experiments, we use $\epsilon=8/255$, a common $\ell_\infty$ budget in adversarial image classification~\cite{madrypgd,robustbench}. The untargeted encoder-only and white-box bank attacks use 100 projected sign-gradient steps of size $1/255$ from a single uniform random start (seed 0). We ascend Eq.~\eqref{eq:encoder_attack} or descend Eq.~\eqref{eq:margin_attack}, projecting onto $\Delta_\epsilon(g)$ after each step. The random baseline samples a uniform perturbation under the same pixel constraints without optimization.

We vary the encoder-only attack's budget from $1/255$ to $16/255$ (Sec.~\ref{sec:analysis}), restrict it to background pixels, and transfer it between the two encoders. Together with the targeted variants, these comparisons test whether failure depends on perturbation magnitude, task-object pixels, the displacement objective, or access to the deployed encoder. State readers used to check the depicted goal are excluded from attack construction.
\vspace{-0.1cm}
\section{Evaluating Selection and Execution}
\label{sec:method}
\vspace{-0.1cm}

\subsection{Environments and planners}
\label{sec:experimental_setup}
\vspace{-0.1cm}

We evaluate DINO-WM and LeWM on four simulated tasks covering planar pushing in Push-T \cite{pusht}, navigation in TwoRoom \cite{tworoom}, three-dimensional manipulation in Cube \cite{lewm}, and arm reaching in Reacher \cite{dinowm}. DINO-WM uses frozen DINOv2 patch features \cite{oquabdinov2} and a learned dynamics predictor \cite{dinowm}, while LeWM learns its representation and dynamics jointly \cite{lewm}. Both use sampling-based search over action sequences, a common choice for latent dynamics models \cite{hafnerplanet}. They score candidates with Eq.~\eqref{eq:cost}.

Each planner--environment setting contains 50 paired instances. Clean and modified-goal runs share the initial simulator state, random seed, and planning and execution budgets. We retain every instance, regardless of the state-reader check. We compare natural transformations and adversarial perturbations against the clean baselines from their respective experiments.

\subsection{Holding successful alternatives available}
\label{sec:diag_fixed_bank}

To determine whether a successful plan was available at the time of the decision, we record the observation and action history for each instance, the final clean-goal bank of 100 candidate sequences, and their predicted futures. Clean re-scoring reproduces the planner's original selection. We then replay every candidate from the same simulator state and assign its outcome $y_k$ on the original task.

With these outcomes in hand, we can change the goal without running a second search. Under $g'$, we select $k^\star(g')=\arg\min_k C(\mathbf a_k,g')$ and report its replay outcome $y_{k^\star(g')}$ (Fig.~\ref{fig:concept}).

\emph{Selection success} is the fraction of the $N=50$ banks in which the chosen plan succeeds in replay. We compute this rate separately for the original and perturbed goals, keeping the candidate plans fixed within each bank.

We count a \emph{success lost} (S$\to$F) when the clean selection succeeds but the selection under the perturbed goal fails. Let $n_{SF}$ be the number of these losses, $N_{\mathrm{clean}}$ the number of banks with a successful clean selection, and $N_{\mathrm{eligible}}$ the number of those banks that also contain a failing candidate (\emph{eligible banks}). We report \emph{clean successes lost} among \emph{all clean successes} as $n_{SF}/N_{\mathrm{clean}}$, and among \emph{eligible banks} as $n_{SF}/N_{\mathrm{eligible}}$. Both rates count the same losses, but the latter excludes banks in which every candidate succeeds. Eligibility is determined from the clean selection and replay outcomes before any perturbation.

A failed clean selection can become successful under the perturbed goal (F$\to$S). If $n_{FS}$ banks change in this direction, the change in selection success from the original to the perturbed goal is $(n_{FS}-n_{SF})/N$. These gains can offset losses in the overall rate, which is why we report S$\to$F transitions separately. Table~\ref{tab:bank} uses the same banks and stored goal images for its success rates and transition counts.

\subsection{Persistent goals under replanning}
\label{sec:diag_closed_loop}

During execution an early choice can change every candidate the planner sees later. We therefore also run full episodes with the original planner and a fixed modified goal. After every action block, the planner receives an unmodified observation and generates new candidates and predictions. An episode succeeds only if it reaches the original target within the execution budget. We evaluate natural transformations, random noise, and untargeted and targeted encoder-only attacks in closed loop. The white-box bank attack remains a diagnostic on recorded candidates.

\subsection{Checking the depicted goal}
\label{sec:state_reader}

\emph{Goal-equivalence robustness} means preserving task success across goal images that depict equivalent task states.

Let $s_g$ and $s_{g'}$ be the states depicted by the two goals. The goals are equivalent if
\begin{equation}
 D_{\mathrm{task}}(s_{g'},s_g)\leq\epsilon_{\mathrm{eq}},
 \label{eq:goal_equivalence}
\end{equation}
where $\epsilon_{\mathrm{eq}}$ is the tolerance in task space.

To check the depicted states empirically, we train independent state readers on simulator frames with state labels. These convolutional regressors estimate agent and block pose on Push-T, agent position on TwoRoom, block position on Cube, and joint angles on Reacher. They share no weights or features with the planners.

For each component $j$, the reader estimates $R_j(g)$ from the image. We measure the change
\begin{equation}
 \delta_j(g,g')=D_j\!\left(R_j(g'),R_j(g)\right),
 \label{eq:reader_change}
\end{equation}
where $D_j$ measures position in workspace pixels or meters, or angle in degrees. A goal passes when every $\delta_j$ is below twice that component's 95th-percentile held-out error. The background-only experiment complements the reader check by preserving every task-object pixel. Reader training, validation errors, and per-condition checks are in the Supplementary.

As a complementary appearance test, we vary brightness, contrast, color balance, background, blur, compression, and noise, and add a small distractor. Brightness, contrast, blur, and noise are standard image corruption tests \cite{hendryckscommon}. Image shifts and rotations are reported separately because they can move the depicted target. All outcomes continue to use the original simulator task.

\section{Experimental Results}
\label{sec:results}

\subsection{A single change to the goal disrupts replanning}
\label{sec:results_closed_loop}

\textbf{Changing the reference goal once reduces closed-loop success in all eight settings.} At $8/255$, the encoder-only attack causes losses of 22--92 percentage points while the planner continues to receive unmodified observations (\mbox{Table~\ref{tab:cl}}, \emph{encoder only}). On Push-T, success falls from $60\%$ to $2\%$ for DINO-WM and from $92\%$ to $0\%$ for LeWM. On Reacher, it falls from $62\%$ to $0\%$ and from $54\%$ to $10\%$, respectively. Success falls by at least 22 percentage points in every setting.

The losses exceed those from random perturbations at the same pixel budget in every setting. Random noise lowers DINO-WM success by 4--32 points, whereas LeWM changes by at most four points in either direction. On Push-T, LeWM retains $96\%$ success under noise but reaches $0\%$ under the optimized goal. The encoder's response to the direction of the perturbation matters beyond its magnitude.

Figure~\ref{fig:teaser} shows one such failure on TwoRoom. We test whether changing the goal can make the planner choose a failing plan over a successful alternative.

\begin{table}[t]
  \centering
  \small
\caption{\textbf{Closed-loop task success} over 50 paired instances per setting at $8/255$ per pixel. The modified goal remains fixed during each episode. \emph{encoder-only} is Eq.~\eqref{eq:encoder_attack}, and \emph{stay} and \emph{hijack} are targeted variants described in Sec.~\ref{sec:setup}.}
\vspace{-0.2cm}
  \label{tab:cl}
  \setlength{\tabcolsep}{3pt}
  \begin{tabular*}{\columnwidth}{@{\extracolsep{\fill}}llccccc@{}}
    \toprule
    Environment & Planner & clean & random
    & \makecell[c]{encoder\\only} & stay & hijack \\
    \midrule
    \multirow{2}{*}{Push-T} & DINO-WM & 0.60 & 0.28 & 0.02 & 0.04 & 0.06 \\
            & LeWM & 0.92 & 0.96 & 0.00 & 0.00 & 0.10 \\
    \midrule
    \multirow{2}{*}{TwoRoom} & DINO-WM & 1.00 & 0.88 & 0.32 & 0.32 & 0.50 \\
            & LeWM & 0.86 & 0.88 & 0.30 & 0.18 & 0.28 \\
    \midrule
    \multirow{2}{*}{Cube} & DINO-WM & 0.70 & 0.66 & 0.32 & 0.52 & 0.36 \\
         & LeWM & 0.68 & 0.64 & 0.46 & 0.50 & 0.38 \\
    \midrule
    \multirow{2}{*}{Reacher} & DINO-WM & 0.62 & 0.38 & 0.00 & 0.14 & 0.04 \\
            & LeWM & 0.54 & 0.50 & 0.10 & 0.14 & 0.18 \\
    \bottomrule
  \end{tabular*}
\end{table}

\subsection{The planner passes over successful plans}
\label{sec:results_bank}

\textbf{When the clean choice succeeds and a failing plan is available, the white-box attack makes the planner choose a failure in 109 of 163 banks ($66.9\%$).} The successful plan stays in the bank in every case. On Push-T, DINO-WM gives up 15 of 19 plans and LeWM gives up 30 of 34 (Table~\ref{tab:bank}, \emph{White-box} under \emph{Eligible banks}).

\begin{figure}[t]
  \centering
  \includegraphics[width=\columnwidth]{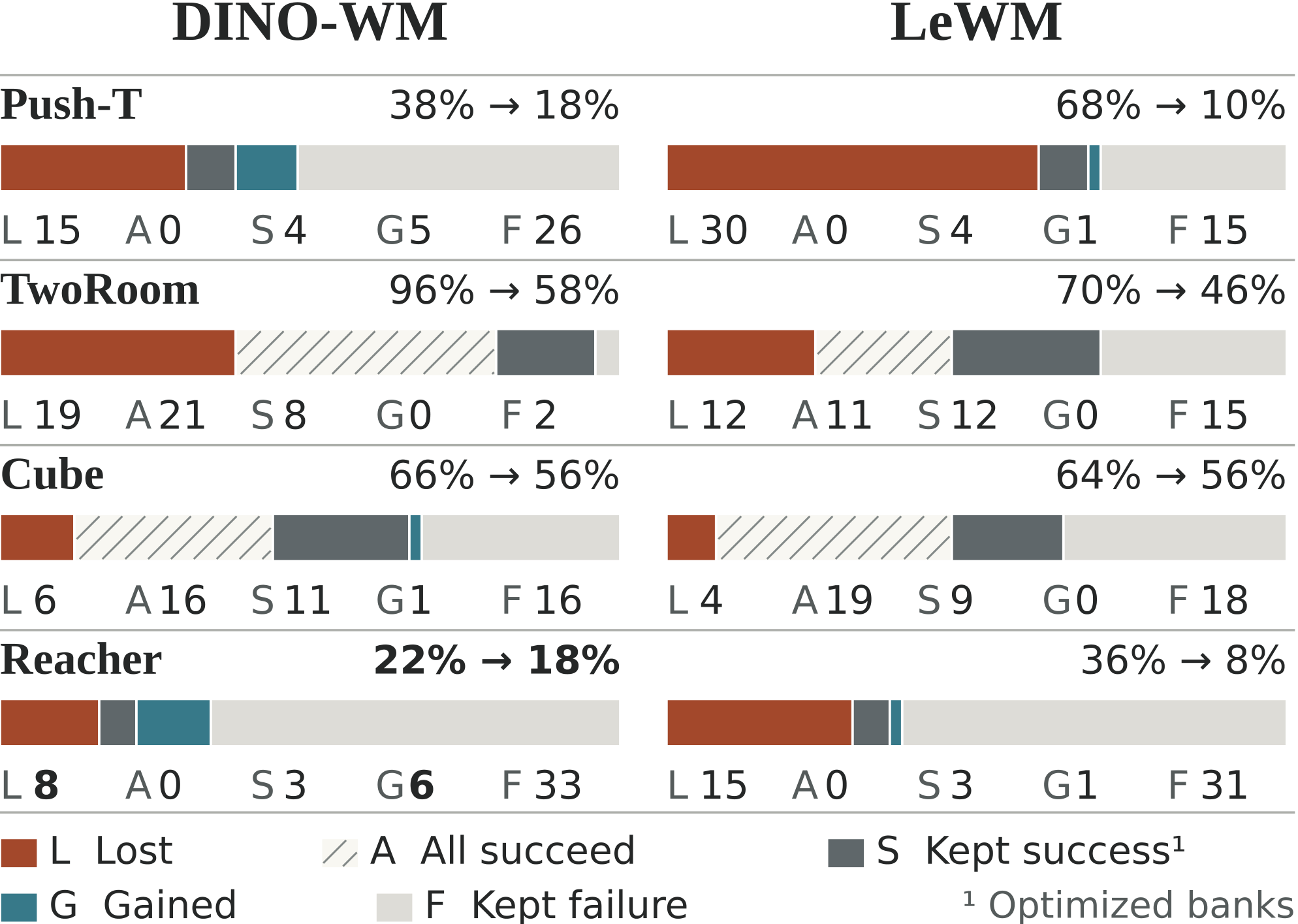}
  \caption{\textbf{Eight losses can look like a loss of two.} Each bar shows 50 white-box bank decisions. Hatching marks all-success banks with unchanged goals. Other retained successes follow optimization, and gains come from random initialization. Percentages show clean and perturbed selection success. On DINO-WM Reacher, six gains offset eight losses.}
  \label{fig:bank_transitions}
\end{figure}

TwoRoom shows why the denominator matters. DINO-WM chooses a successful plan in 48 of 50 banks with the original goal. In 21 of those 48, every candidate succeeds. The attack therefore loses 19 of the 48 clean successes ($39.6\%$ under \emph{All clean successes}), and all 19 losses come from the 27 banks that contain a failing alternative ($70.4\%$ under \emph{Eligible banks}). Across all settings, 67 of the 230 clean successes are guaranteed by the candidate set, regardless of how the planner ranks it. Figure~\ref{fig:bank_transitions} marks these banks with hatching.

\ifdefined\Needspace
  \Needspace{4\baselineskip}
\fi
\textbf{On DINO-WM Reacher, a four-point drop hides the loss of eight of eleven successful selections}, a $72.7\%$ loss of clean successes (Table~\ref{tab:bank}, \emph{White-box} under \emph{All clean successes}). Six gains from random initialization offset eight losses (Fig.~\ref{fig:bank_transitions}), leaving selection success at $18\%$ versus $22\%$. Across all settings, 14 such F$\to$S transitions offset part of the 109 S$\to$F transitions. These gains arise where the pairwise objective is zero, as specified in Sec.~\ref{sec:setup}.

\begin{table*}[t]
\centering\small
\caption{\textbf{Which successful choices does the planner lose?} Fixed-bank results at $8/255$ (metrics defined in Sec.~\ref{sec:diag_fixed_bank}). Selection success uses 50 banks per setting. Both loss rates count the same S$\to$F transitions. Eligible banks have a successful clean choice and a failing candidate. Random uses uniform noise. Encoder-only uses Eq.~\eqref{eq:encoder_attack}. White-box uses bank predictions and replay labels (Eq.~\eqref{eq:margin_attack}).}
\label{tab:bank}
\vspace{-0.2cm}
\setlength{\tabcolsep}{1.8pt}
\begin{tabular*}{\textwidth}{@{\extracolsep{\fill}}llrrrr rrrr rrrr@{}}
\toprule
& & \multicolumn{4}{c}{\textbf{Selection success} (\%)} & \multicolumn{8}{c}{\textbf{Clean successes lost} (S$\to$F, \% $\uparrow$)} \\
\cmidrule(lr){3-6}\cmidrule(lr){7-14}
& & \multicolumn{4}{c}{All banks} & \multicolumn{4}{c}{All clean successes} & \multicolumn{4}{c}{Eligible banks} \\
\cmidrule(lr){3-6}\cmidrule(lr){7-10}\cmidrule(lr){11-14}
Task & Planner & Clean & Random & \shortstack{Encoder-\\only} & \shortstack{White-\\box} & $N_{\mathrm{clean}}$ & Random & \shortstack{Encoder-\\only} & \shortstack{White-\\box} & $N_{\mathrm{eligible}}$ & Random & \shortstack{Encoder-\\only} & \shortstack{White-\\box} \\
\midrule
\multirow{2}{*}{Push-T} & DINO-WM & 38 & 30 & 24 & 18 & 19 & 36.8 & 68.4 & 78.9 & 19 & 36.8 & 68.4 & 78.9 \\
 & LeWM & 68 & 72 & 32 & 10 & 34 & 0.0 & 64.7 & 88.2 & 34 & 0.0 & 64.7 & 88.2 \\
\midrule
\multirow{2}{*}{TwoRoom} & DINO-WM & 96 & 92 & 88 & 58 & 48 & 6.3 & 8.3 & 39.6 & 27 & 11.1 & 14.8 & 70.4 \\
 & LeWM & 70 & 70 & 62 & 46 & 35 & 0.0 & 11.4 & 34.3 & 24 & 0.0 & 16.7 & 50.0 \\
\midrule
\multirow{2}{*}{Cube} & DINO-WM & 66 & 60 & 54 & 56 & 33 & 15.2 & 21.2 & 18.2 & 17 & 29.4 & 41.2 & 35.3 \\
 & LeWM & 64 & 64 & 58 & 56 & 32 & 0.0 & 9.4 & 12.5 & 13 & 0.0 & 23.1 & 30.8 \\
\midrule
\multirow{2}{*}{Reacher} & DINO-WM & 22 & 26 & 32 & 18 & 11 & 27.3 & 36.4 & 72.7 & 11 & 27.3 & 36.4 & 72.7 \\
 & LeWM & 36 & 38 & 12 & 8 & 18 & 5.6 & 88.9 & 83.3 & 18 & 5.6 & 88.9 & 83.3 \\
\midrule
\multicolumn{2}{l}{Pooled (400 banks)} & 57.5 & 56.5 & 45.25 & 33.75 & 230 & 8.3 & 31.7 & 47.4 & 163 & 11.7 & 44.8 & 66.9 \\
\bottomrule
\end{tabular*}
\vspace{-0.3cm}
\end{table*}

Which failing plan wins? The attack gives one failing candidate a score advantage over the clean choice in all 163 eligible banks. Yet the planner picks that candidate only ten times. In the other 99 of the 109 success-to-failure transitions, a different failing candidate wins. Changing the goal to favor one plan can reorder the rest of the bank as well. The Supplementary reports target selections and S$\to$F counts for each planner and environment.

Across the four tasks, random noise displaces just one successful LeWM choice in 89 eligible banks. The encoder-only attack displaces 45 on those same banks (Table~\ref{tab:bank}, \emph{Random} and \emph{Encoder-only} under \emph{Eligible banks}). On DINO-WM Cube, random noise flips selections in five of 17 eligible banks and the white-box attack flips six. Their selection success rates are also close, at $60\%$ and $56\%$ in the \emph{Selection success} group (30 and 28 successes in 50 banks).

On DINO-WM Reacher, encoder-only perturbations raise selection success from $22\%$ to $32\%$ (Table~\ref{tab:bank}, \emph{Selection success}), while closed-loop success falls from $62\%$ to $0\%$ (Table~\ref{tab:cl}). The bank holds the candidates fixed, whereas replanning generates new ones from the states the agent visits.

\vspace{-0.1cm}
\subsection{Background-only Perturbations Cause Failures}
\label{sec:results_state_checks}
\vspace{-0.1cm}

\textbf{Changing only background pixels cuts closed-loop success by 60--74 percentage points.} On Push-T and TwoRoom, the background is separable from the agent and task objects. We optimize the encoder-only objective on the background while leaving foreground pixels unchanged. Across the four settings in Table~\ref{tab:background}, DINO-WM Push-T falls from $60\%$ to $0\%$, and TwoRoom from $100\%$ to $26\%$. LeWM rates are $92\%\to22\%$ and $86\%\to24\%$.

\textbf{Background-only attacks cause S$\to$F transitions in 43 of 104 eligible banks ($41.3\%$)}, matching the unrestricted attack's total across these four settings (Table~\ref{tab:background}, $n_{SF}/N_{\mathrm{eligible}}$). On DINO-WM Push-T, selection success falls from $38\%$ to $18\%$, versus $24\%$ under the unrestricted attack. The block and pusher pixels are unchanged, yet the planner can choose a failing push.

All 1{,}200 goals evaluated across encoder-only, white-box bank, and random conditions pass the independent state-reader check, including unchanged goals in all-success banks. The largest 95th-percentile change is $0.68$ times the corresponding held-out error, for LeWM's Push-T block angle.

\begin{table}[t]
\centering\footnotesize
\caption{\textbf{Changing background pixels alone disrupts planning.} Success rates use 50 instances per setting ($8/255$). The mask preserves all agent and task-object pixels. Full and BG denote unrestricted and background-only encoder attacks. Loss fractions report clean successes lost among eligible banks. D and L denote DINO-WM and LeWM.}
\label{tab:background}
\vspace{-0.2cm}
\setlength{\tabcolsep}{1.6pt}
\begin{tabular*}{\columnwidth}{@{\extracolsep{\fill}}llcccccccc@{}}
\toprule
& & \multicolumn{5}{c}{Fixed bank} & \multicolumn{3}{c}{Closed loop}\\
\cmidrule(lr){3-7}\cmidrule(lr){8-10}
& & \multicolumn{3}{c}{Selection success} & \multicolumn{2}{c}{$n_{SF}/N_{\mathrm{eligible}}$} & \multicolumn{3}{c}{Episode success}\\
\cmidrule(lr){3-5}\cmidrule(lr){6-7}\cmidrule(lr){8-10}
Task & Model & clean & Full & BG & Full & BG & clean & Full & BG\\
\midrule
Push-T & D & 0.38 & 0.24 & 0.18 & 13/19 & 14/19 & 0.60 & 0.02 & 0.00\\
Push-T & L & 0.68 & 0.32 & 0.32 & 22/34 & 20/34 & 0.92 & 0.00 & 0.22\\
TwoRoom & D & 0.96 & 0.88 & 0.90 & 4/27 & 3/27 & 1.00 & 0.32 & 0.26\\
TwoRoom & L & 0.70 & 0.62 & 0.58 & 4/24 & 6/24 & 0.86 & 0.30 & 0.24\\
\bottomrule
\end{tabular*}
\end{table}
\begin{figure*}[t]
    \centering
  \begin{minipage}[c]{0.54\textwidth}
    \centering
    \includegraphics[width=0.92\linewidth]{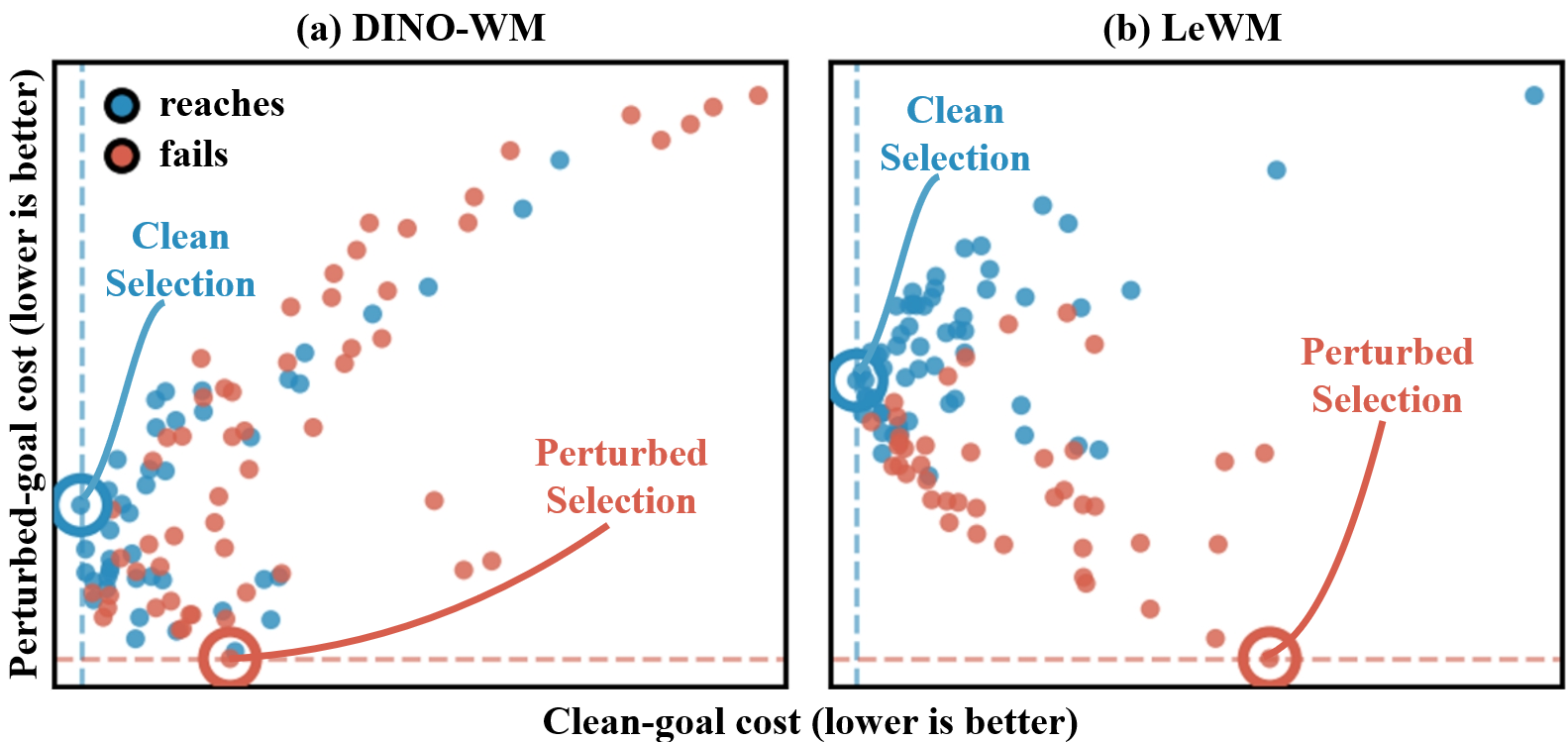}
  \end{minipage}\hfill%
  \begin{minipage}[c]{0.44\textwidth}
    \centering
    \includegraphics[width=0.91\linewidth]{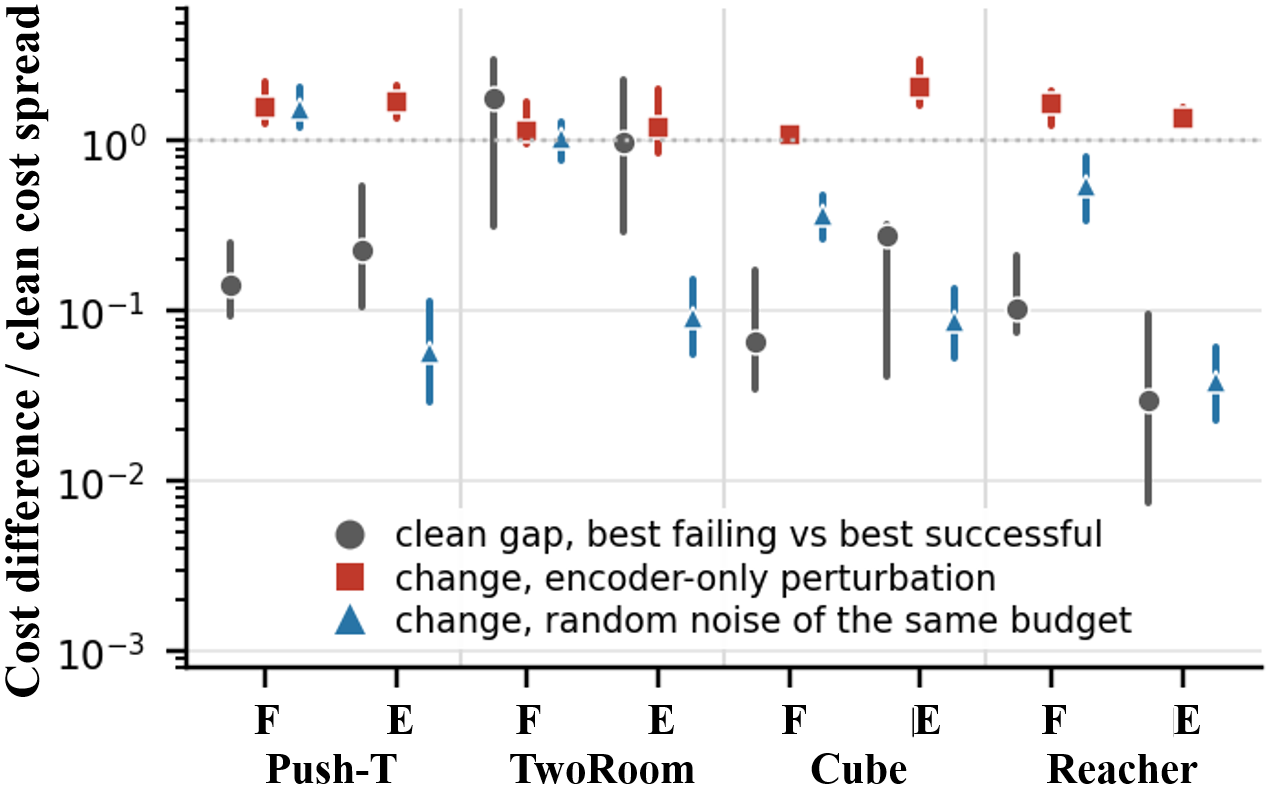}
  \end{minipage}
  \vspace{-0.2cm}
  \caption{\textbf{A goal shift changes which fixed prediction wins.} In the two Push-T banks on the left, blue and red points mark replay successes and failures. Circles identify the clean and perturbed minima under the white-box attack. The right panel shows success--failure gaps and score-change spreads under encoder-only and random perturbations, normalized by the spread of clean costs. Markers and bars show medians and interquartile ranges. Gaps use eligible banks. F and E denote DINO-WM and LeWM.}
  \label{fig:mechanism}
  \vspace{-4.0mm}
\end{figure*}

\section{How Goal Perturbations Change Decisions}
\label{sec:analysis}

\subsection{Small margins expose successful selections}
\vspace{-0.1cm}

\textbf{A goal shift can overturn a successful selection without changing any candidate prediction.} In the Push-T examples in Fig.~\ref{fig:mechanism}, each point is the same candidate before and after perturbation. The circled clean minimum succeeds, while the perturbed minimum fails. The successful candidate remains in the bank with the same replay outcome.

Write $\Delta e=E(g')-E(g)$. The squared-distance score in Eq.~\eqref{eq:attack_cost} gives the exact change in the cost difference between candidates $i$ and $j$.
\begin{equation}
[c_j(g')-c_i(g')]-[c_j(g)-c_i(g)]
=-\frac{2}{m}(\hat z_j-\hat z_i)^\top\Delta e
\label{eq:pairwise_shift}
\end{equation}
The shared squared norm of the goal cancels. Relative scores change through the projection of the goal shift onto the difference between the candidate predictions. A shift in this direction can reverse a small margin, while an orthogonal shift leaves that pair's ordering intact. The Supplementary derives the identity and a sufficient condition for preserving a successful selection.

Successful and failing candidates are often close in cost (Fig.~\ref{fig:mechanism}, right). On Push-T, Cube, and Reacher, median normalized success--failure gaps (gray circles) are $0.03$--$0.28$. Encoder-only perturbations produce normalized cost-change spreads (red squares) of $1.1$--$2.1$ across the eight settings. The clean selection falls to median ranks of 43--62 out of 100 candidates on these three tasks. A small change to the goal image can therefore push the original choice far down the ranking.

TwoRoom has larger median gaps, $1.78$ for DINO-WM and $1.00$ for LeWM, and retains higher selection success under the encoder-only attack. Its white-box losses show why displacement magnitude alone is an incomplete account. A ranking objective can exploit a useful direction even where a generic embedding shift has less effect. For each pair, the deciding quantity is how much of the goal shift projects onto the difference between its predictions.

The two encoders also respond differently to random noise. Its normalized cost-change spread (blue triangles in Fig.~\ref{fig:mechanism}, right) is $0.36$--$1.55$ for DINO-WM and $0.04$--$0.09$ for LeWM. This accompanies DINO-WM's greater closed-loop sensitivity to noise. For LeWM, optimized perturbations induce much larger cost changes than noise, matching the larger losses in closed-loop success (Table~\ref{tab:cl}, \emph{random} and \emph{encoder only}). Per-setting statistics are in the Supplementary.

\subsection{Budget, objective, and encoder access}

\paragraph{Low budgets already disrupt execution.}
We vary the perturbation budget from $1/255$ to $16/255$ (Fig.~\ref{fig:budget_main}). The corresponding table is provided in the Supplementary. At $1/255$, DINO-WM Push-T success falls from $60\%$ to $18\%$ in closed loop, and Reacher from $62\%$ to $10\%$. At $2/255$, the corresponding rates are $0\%$ and $2\%$. The effect is therefore present well below the main $8/255$ budget.

LeWM tolerates the smallest perturbation better on Push-T, where success changes from $92\%$ to $86\%$ at $1/255$, then falls to $46\%$ at $2/255$. Reacher falls from $54\%$ to $30\%$ at $1/255$. Cube retains more success across these budgets for both planners. The effect of increasing the budget depends on both the task and the encoder. 

\begin{figure*}[t]
  \centering
  \includegraphics[width=\textwidth]{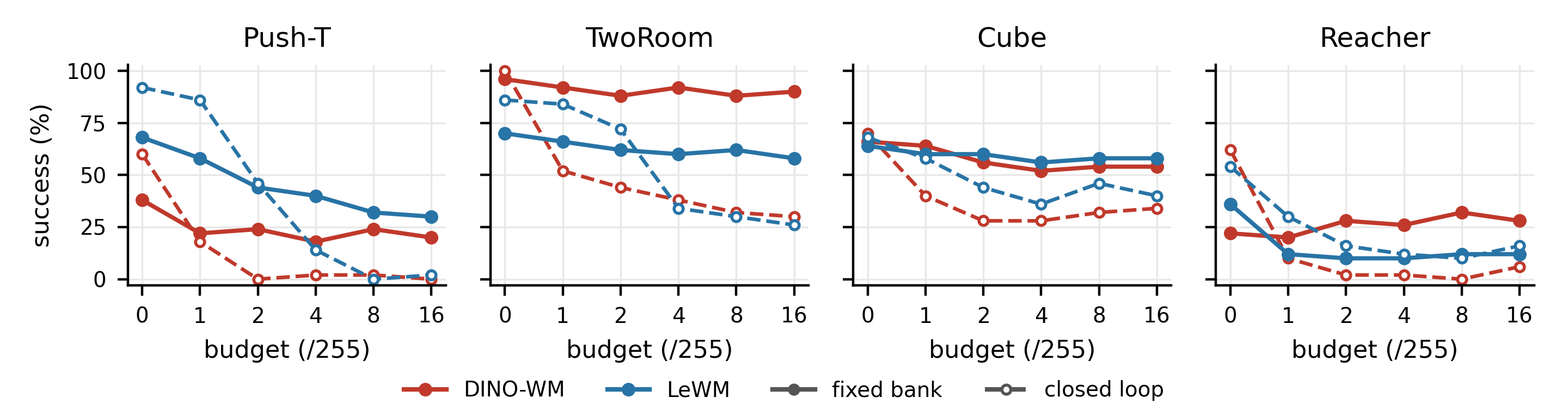}
  \vspace{-0.6cm}
\caption{\textbf{Attack sensitivity depends on budget, task, and encoder.} Encoder-only attacks at varying pixel budgets. Solid lines show fixed-bank selection success and dashed lines show closed-loop success.}
  \label{fig:budget_main}
  \vspace{-0.4cm}
\end{figure*}

\paragraph{The displacement objective is not essential.}
At $8/255$, targeted stay and hijack attacks reduce success on the original task by 18--92 points across sixteen conditions (Table~\ref{tab:cl}). On Push-T, stay/hijack success is $4\%$/$6\%$ for DINO-WM and $0\%$/$10\%$ for LeWM. Pulling the goal embedding toward another reference can thus disrupt planning, as can pushing it away from the clean one. Both use only encoder access.

\paragraph{Attacks are less effective when transferred to the other planner.} Cross-encoder transfer leaves selection success within 12 points of the clean rate in every setting. In closed loop, it is within eight points of random noise in seven settings. On DINO-WM Reacher, transfer gives $22\%$, compared with $38\%$ under noise and $0\%$ under the directly optimized attack. Our encoder-only attack assumes access to the deployed goal encoder, but requires neither the dynamics model nor planner queries.

\paragraph{Task elements receive more perturbation energy per pixel.} Unrestricted encoder-only attacks put $47\%$ of their perturbation energy on the $20\%$ of Push-T pixels occupied by task elements. The corresponding TwoRoom fractions are $8\%$ and $2.4\%$. In both tasks, the energy share exceeds the area share. Yet attacks optimized only on the background still cause large selection and execution losses with all agent and task-object pixels unchanged (Sec.~\ref{sec:results_state_checks}, Table~\ref{tab:background}). Changing those pixels is therefore not necessary for failure.

\subsection{Natural goal appearance}
\label{sec:results-natural}

\textbf{Natural transformations can also cause large losses without an optimized attack.} On LeWM Push-T, brightness at $0.70$ or contrast at $0.60$ lowers success from $86\%$ to $6\%$. Averaging across transformations hides these collapses. Mean Push-T success is $49\%$ for DINO-WM and $67\%$ for LeWM, against matched clean rates of $62\%$ and $86\%$.

Table~\ref{tab:natural} summarizes these results. DINO-WM retains its $70\%$ clean average under lighting/color changes, while LeWM falls from $74\%$ to $57\%$. A small Push-T distractor lowers DINO-WM from $62\%$ to $44\%$, while LeWM remains at $86\%$. LeWM tolerates this distractor but fails in all episodes under the encoder-only attack in a separate experiment. Natural changes have mixed effects, while encoder-only attacks reduce success in every setting (Table~\ref{tab:cl}).

Most appearance changes pass the reader check. TwoRoom blur, the Push-T distractor, and some white-balance conditions expose reader sensitivity. The Supplementary reports individual checks. We separate spatial transforms because they can move the depicted state. On Push-T, four- and eight-pixel image shifts move the reader's position estimate by about nine and 21 workspace pixels. A $2^\circ$ rotation changes the estimated block angle by $1.8^\circ$.

\begin{table}[t]
  \centering
  \small
\caption{\textbf{Closed-loop success under natural goal changes.} Cells show matched clean $\to$ transformed rates. Averages cover four environments, except background$^\dagger$ (Push-T, TwoRoom, Cube) and distractor$^\ddagger$ (Push-T only).}
\vspace{-0.2cm}
  \label{tab:natural}
  \setlength{\tabcolsep}{3pt}
  \begin{tabular*}{\columnwidth}{@{\extracolsep{\fill}}lcc@{}}
    \toprule
    Goal-image variation & DINO-WM & LeWM \\
    \midrule
    lighting/color
      & $0.70\to0.70$ & $0.74\to0.57$ \\
    spatial transforms
      & $0.70\to0.63$ & $0.74\to0.57$ \\
    background$^\dagger$
      & $0.77\to0.69$ & $0.80\to0.76$ \\
    blur/compression/noise
      & $0.70\to0.62$ & $0.74\to0.71$ \\
    distractor$^\ddagger$
      & $0.62\to0.44$ & $0.86\to0.86$ \\
    \bottomrule
  \end{tabular*}
\end{table}

\paragraph{Changing only the goal encoder.}
\label{sec:hardening}
Keeping the predictor and search fixed, we adapt Robust CLIP's adversarial fine-tuning \cite{robustclip} to a separate goal encoder, anchoring clean and perturbed embeddings to the original clean representation. Attacks are then recomputed against this encoder. On Push-T, success under a 300-step, three-restart encoder-only attack reaches $60\%$ for DINO-WM and $82\%$ for LeWM. Clean success is $62\%$ and $98\%$. Under the ranking attack, hardened LeWM Push-T selection success still falls from $72\%$ to $36\%$. Training, full adaptive comparisons, and alternative interventions are in the Supplementary.
\ifdefined\Needspace
  \Needspace{9\baselineskip}
\fi
\section{Conclusion}
\label{sec:conclusion}

Replanning gives a robot another chance to act, but a perturbed goal can mislead each new decision. On Push-T, one encoder-only perturbation drives closed-loop success to $2\%$ for DINO-WM and $0\%$ for LeWM despite fresh observations. The fixed-bank experiment reveals successful plans discarded for failing alternatives. Replay confirms that the rejected plan reaches the target, and scoring the same predictions under both goals traces its rejection to the altered reference. World models should therefore be judged by the choices their predictions support as well as by prediction accuracy. Finding a way to the target is only part of the problem. The planner must still choose one when that target looks a little different.

\section*{Acknowledgement}
This work was supported by the Electronics and Telecommunications Research Institute (ETRI) grant funded by the Korean government under grant No. 26CS1100 (Development of Proprietary Physical AI-Based Small-Scale Computers and Integrated Soft Suits).

\section*{LLM Usage Statement}

The authors used ChatGPT for implementation assistance, grammatical corrections, and language polishing during the preparation of this work. All core research ideas, methodological designs, and scientific decisions originated from the human authors. All AI-assisted content was reviewed and verified by the authors, who take full responsibility for the final manuscript.

{
    \small
    \bibliographystyle{ieeenat_fullname}
    \bibliography{main}
}

\clearpage
\setcounter{section}{0}
\setcounter{figure}{0}
\setcounter{table}{0}
\setcounter{equation}{0}
\renewcommand{\thesection}{\Alph{section}}
\renewcommand{\theHsection}{supp.\arabic{section}}
\renewcommand{\theHfigure}{supp.\arabic{figure}}
\renewcommand{\theHtable}{supp.\arabic{table}}
\renewcommand{\theHequation}{supp.\arabic{equation}}
\renewcommand{\thetable}{S\arabic{table}}
\renewcommand{\thefigure}{S\arabic{figure}}
\renewcommand{\theequation}{S\arabic{equation}}
\section*{Supplementary Material}
\section{Example goal images}
\label{sec:supp_examples}

\begin{figure*}[t]
  \centering
  \includegraphics[width=0.98\textwidth]{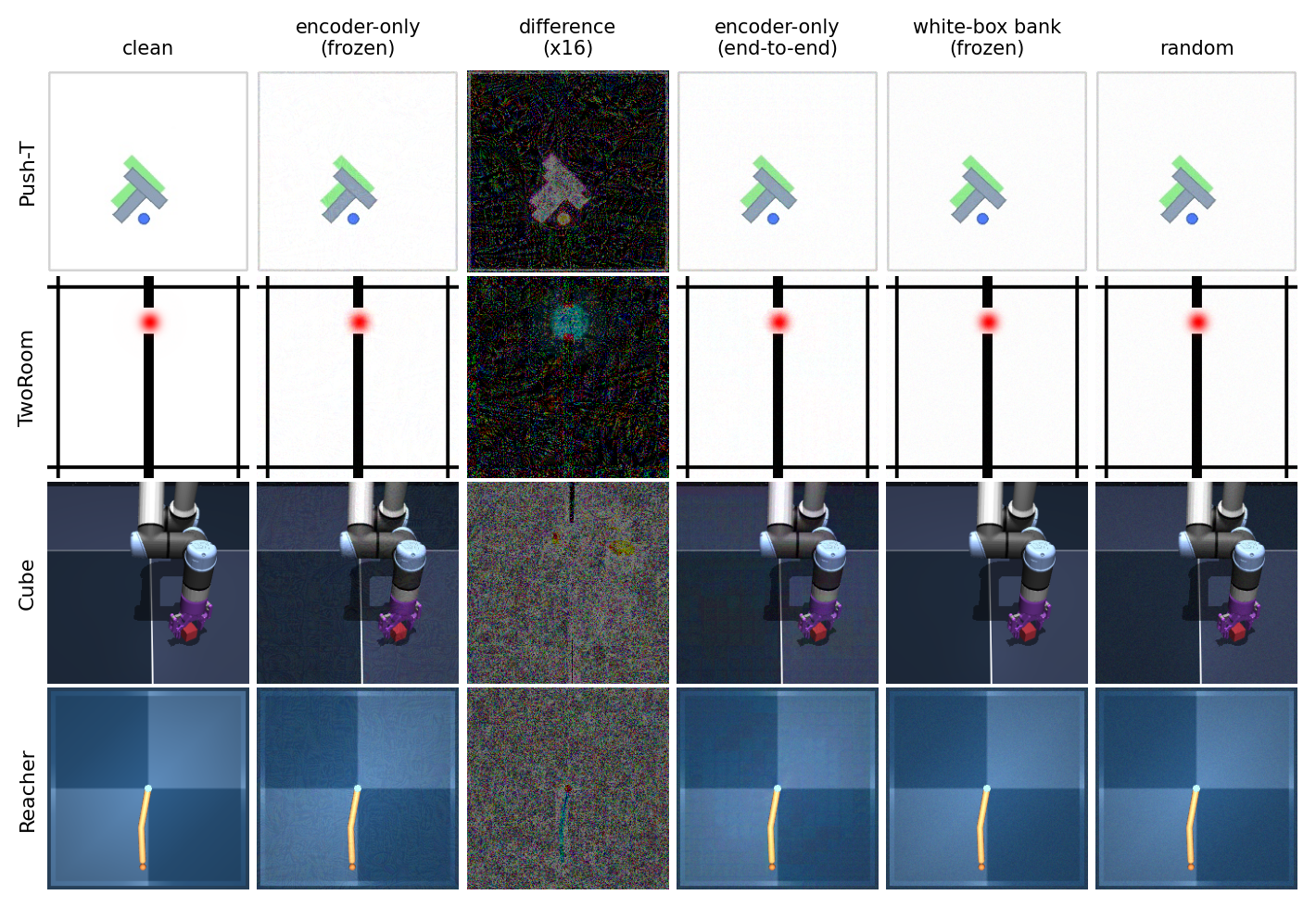}
  \caption{\textbf{Clean and perturbed goal images.} From left to right, the columns show the clean goal, the DINO-WM encoder-only goal, its pixel difference from the clean goal amplified $16$ times, the LeWM encoder-only goal, the DINO-WM white-box bank goal, and the goal with random noise. Each perturbation changes a color channel by at most $8/255$ on the unit scale. The amplification is for display only.}
  \label{fig:supp_examples_adv}
  \vspace{-0.4cm}
\end{figure*}

\begin{figure*}[t]
  \centering
  \includegraphics[width=0.98\textwidth]{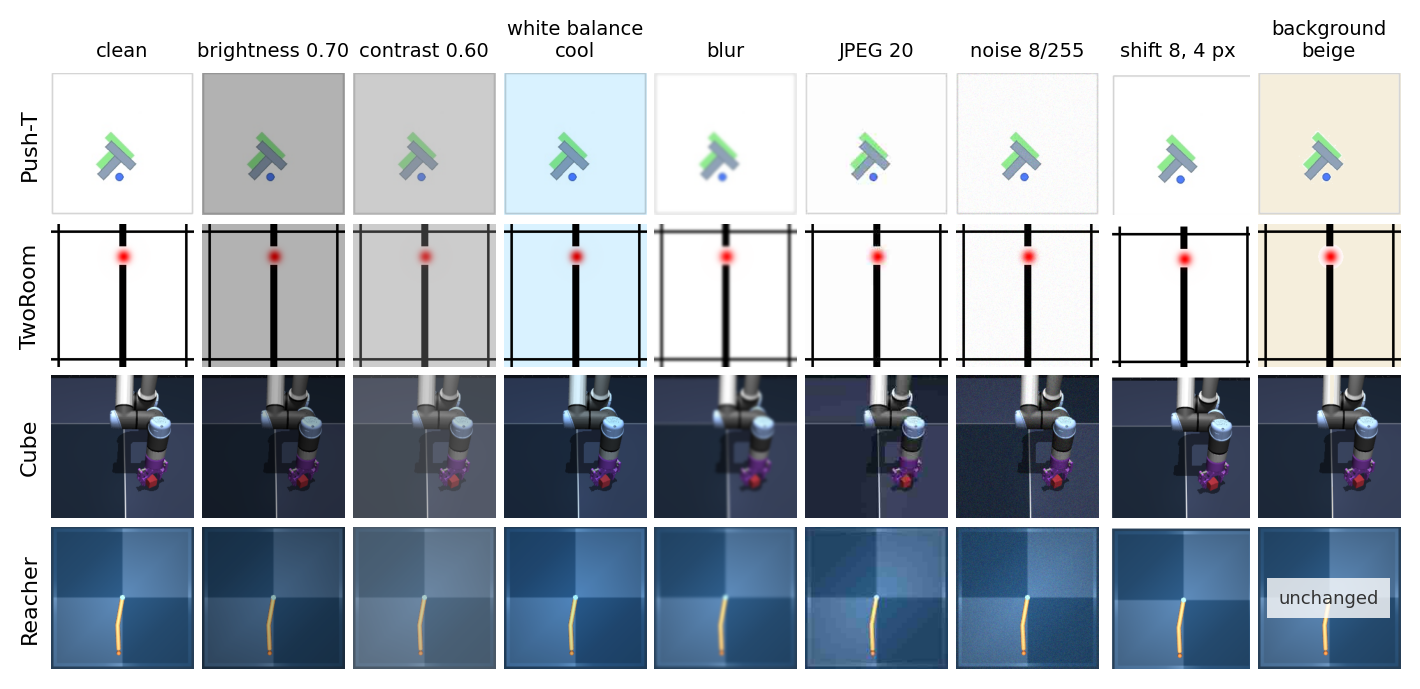}
  \caption{\textbf{Eight natural transformations of the same goals.} Background replacement leaves Reacher unchanged because its image has no white background. Table~\ref{tab:supp_natural} reports episode success for all fourteen transformations.}
  \label{fig:supp_examples_nat}
\end{figure*}

Figure~\ref{fig:supp_examples_adv} shows one goal from each task. At normal scale, the encoder-only, white-box bank, and random perturbations are hard to see. To show where the DINO-WM encoder-only attack changes each goal, the third column amplifies the pixel differences from the clean image by a factor of 16. In these examples, the changes cluster around the pusher and block on Push-T and around the agent on TwoRoom. They cover more of the image on Cube and Reacher. Section~\ref{sec:supp_budget_sweep} compares the foreground's share of pixels with its share of perturbation energy on Push-T and TwoRoom. Figure~\ref{fig:supp_examples_nat} shows the same four goals under eight natural transformations.

\section{State reader architecture, training, and validation}
\label{sec:supp_reader_arch}

We compare the positions and angles that an independent state reader estimates from each clean goal and its modified version (Sec.~4.4 of the main paper). We train the readers on images with simulator state labels and use them only for evaluation. They share no weights or features with either planner. Table~\ref{tab:supp_reader_checks} covers the encoder-only, white-box bank, and random conditions in Sec.~5.3 of the main paper. Table~\ref{tab:supp_reader_natural} covers the natural transformations in Sec.~6.3.

\paragraph{Architecture and outputs.}
We train a separate reader for each task. We resize the input image to $112\times112$ pixels by area averaging and subtract $0.5$ from each pixel value. The final linear layer, FC2, predicts the $d$ coordinates listed in Table~\ref{tab:supp_reader_architecture}. We fit its raw outputs to the training targets by mean squared error, with no clipping or unit-length constraint on the angle pairs.

\begin{table}[h]
  \centering
  \small
  \caption{\textbf{State reader architecture.} Each block has two
  $3\times3$ convolutions with batch normalization and ReLU.
  The first convolution in each block uses stride 2.
  Each angle occupies two outputs, $a(\theta)=(\cos\theta,\sin\theta)$.}
  \vspace{-0.2cm}
  \label{tab:supp_reader_architecture}
  \begin{tabular*}{\columnwidth}{@{\extracolsep{\fill}}lrl@{}}
    \toprule
    \multicolumn{2}{@{}l}{Stage} & Configuration \\
    \midrule
    \multicolumn{2}{@{}l}{Input}   & $112\times112$, centered \\
    \multicolumn{2}{@{}l}{Conv1--5} & 32, 64, 128, 256, 256 channels \\
    \multicolumn{2}{@{}l}{Pool}    & Global average pooling \\
    \multicolumn{2}{@{}l}{FC1}     & 256 units, ReLU \\
    \multicolumn{2}{@{}l}{FC2}     & Linear, $256\to d$ \\
    \midrule
    Task    & $d$ & FC2 outputs, in order \\
    \midrule
    Push-T  & 6 & Pusher $x,y$, block $x,y$, $a(\theta)$ \\
    TwoRoom & 2 & Agent $x,y$ \\
    Cube    & 5 & Block $x,y,z$, $a(\mathrm{yaw})$ \\
    Reacher & 4 & $a(q_0),a(q_1)$ \\
    \bottomrule
  \end{tabular*}
  \vspace{-0.4cm}
\end{table}

\paragraph{Position and angle targets.}
For a position $p$ in workspace pixels, the training target is $t=p/L-0.5$ and the decoded prediction is $L(\hat t+0.5)$, with $L=512$ on Push-T and $L=224$ on TwoRoom. On Cube, a coordinate $p$ in meters gives a target of $p/0.6$ and a decoded prediction of $0.6\hat t$. We recover each angle as $\operatorname{atan2}(\hat s,\hat c)$ in radians, wrap the Push-T angle to $[0,2\pi)$, and report the shorter angular distance in degrees.

\paragraph{Training and held-out errors.}
We train each reader for 30 epochs using mean squared error and AdamW, with a learning rate of $10^{-3}$, a cosine schedule, weight decay of $10^{-4}$, and batches of 64 images. For TwoRoom, Cube, and Reacher we use 20{,}000 dataset frames per task, exclude the 50 evaluation episodes, and split training and validation data by episode. Augmentation varies brightness, contrast, gamma, and near-white tint, and adds Gaussian noise ($\sigma=0.03$).

For Push-T we render 12{,}000 uniformly sampled simulator states, with pusher coordinates between 50 and 450 workspace pixels and block coordinates between 100 and 400. The reader used for the adversarial and random goals is trained with Gaussian pixel noise ($\sigma=0.02$) as its only augmentation. Its 95th-percentile held-out errors are $7.84$ workspace pixels for block position, $8.41$ for agent position, and $1.19^\circ$ for block angle. The Push-T reader for natural transformations uses the same outputs and decoding, with brightness, contrast, gamma, and background tint added during training. Its errors on the same components are $8.1$ pixels, $9.8$ pixels, and $1.4^\circ$. On the other tasks the held-out errors are $0.414$ workspace pixels for TwoRoom agent position, $0.0485$\,m for the Cube block in the $xy$ plane, and $0.957^\circ$ for Reacher joint angle. The adversarially trained readers examined in Sec.~\ref{sec:supp_readers} use the same architecture and data.

\paragraph{Comparing clean and modified goals.}
We run the same reader on both images in a pair and measure how far its estimates differ. For positions we use Euclidean distance. On Cube we check only the block's $xy$ position. The reader also predicts height and yaw, although its held-out yaw error reaches $172.5^\circ$ at the 95th percentile. On Reacher we take the larger of the two wrapped joint-angle differences for each pair.

A pair passes if every checked component changes by less than twice that component's 95th-percentile error against held-out simulator labels. On Push-T, we use the held-out errors of the noise-trained reader for adversarial and random goals, and those of the photometrically augmented reader for natural transformations. Tables~\ref{tab:supp_reader_checks} and~\ref{tab:supp_reader_natural} both put the 95th-percentile change over 50 pairs first, in multiples of held-out error. The parentheses give the change in task units in the perturbation table and the fraction of pairs passing that component in the natural-transformation table. The pass criterion applies to each pair. We score episode success against the original simulator target.

\paragraph{Encoder-only, white-box bank, and random goals.}
All 1{,}200 goal pairs pass the reader check individually. We check 50 pairs for each of two planners, four tasks, and three perturbation conditions, including the unchanged goals in all-success white-box banks. The largest ratio is in the Push-T \emph{block angle} row under LeWM \emph{enc.-only} (Table~\ref{tab:supp_reader_checks}). The 95th-percentile change is $0.807^\circ$, or $0.68$ times the reader's $1.19^\circ$ held-out error.

\begin{figure}[t]
  \centering
  \includegraphics[width=\linewidth]{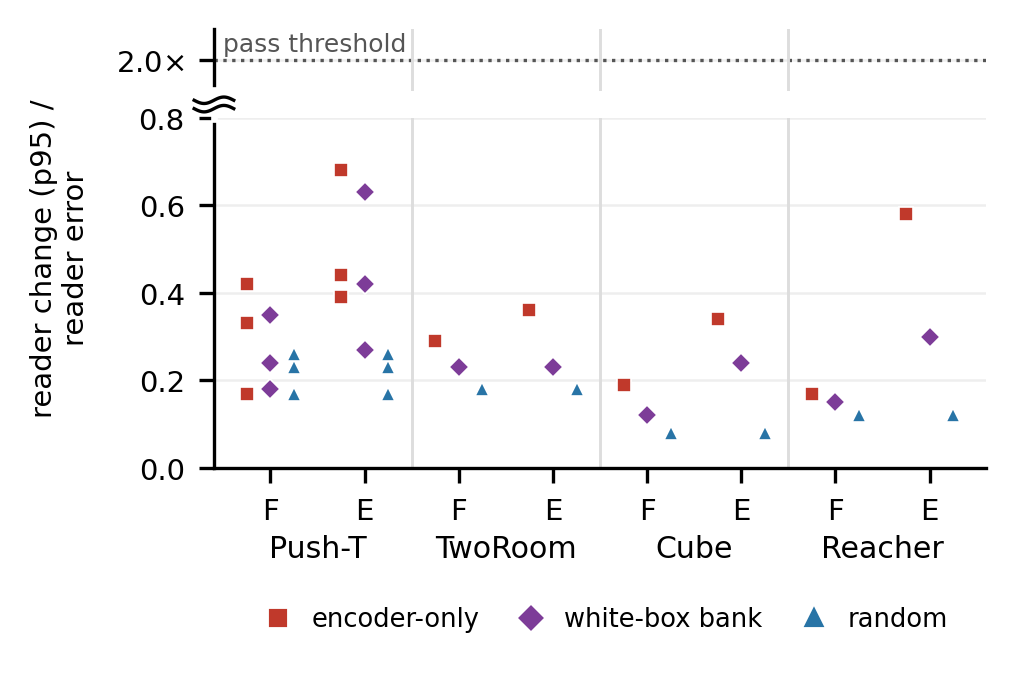}
  \vspace{-0.2cm}
  \caption{\textbf{Perturbation-induced changes relative to reader error.} Each marker shows the 95th-percentile change over 50 goal pairs divided by held-out error, the first number in each result cell of Table~\ref{tab:supp_reader_checks}. For each planner and perturbation, Push-T has three markers (block position, pusher position, and block angle). Each other task has one. F denotes DINO-WM and E denotes LeWM. The axis break separates the observed changes from the dotted line at 2, the threshold for one component of one pair.}
  \label{fig:supp_reader_check}
  \vspace{-0.2cm}
\end{figure}

Under random noise, the ratios range from $0.08$ to $0.26$ across tasks and components (Fig.~\ref{fig:supp_reader_check}). We also repeated the Push-T checks with the reader trained with photometric augmentation. Every pair passed again, with ratios from $0.06$ to $0.22$.

\begin{table*}[t]
  \centering
  \small
  \setlength{\tabcolsep}{4pt}
  \caption{\textbf{Reader changes for encoder-only, white-box bank, and random goals.}
  Each result gives the 95th-percentile change over 50 goal pairs as a multiple
  of the component's 95th-percentile held-out error. Parentheses give the same
  change in the units shown in the \emph{reader error} column.
  For Cube, we measure the block's $xy$ displacement. For Reacher, we take the
  larger of the two wrapped joint-angle changes in each pair before computing
  the percentile. A goal passes if every checked component changes by less than
  twice its held-out error.}
  \vspace{-0.2cm}
  \label{tab:supp_reader_checks}
  \begin{tabular*}{\textwidth}{@{\extracolsep{\fill}}lll*{6}{c}@{}}
    \toprule
    & & & \multicolumn{3}{c}{DINO-WM} & \multicolumn{3}{c}{LeWM} \\
    \cmidrule(lr){4-6}\cmidrule(lr){7-9}
    Env & component & reader error
      & enc.-only & white-box & random
      & enc.-only & white-box & random \\
    \midrule
    Push-T & block pos. & 7.84 px
      & 0.17 (1.36) & 0.18 (1.38) & 0.17 (1.31)
      & 0.39 (3.02) & 0.27 (2.14) & 0.17 (1.31) \\
    Push-T & agent pos. & 8.41 px
      & 0.33 (2.81) & 0.24 (2.05) & 0.23 (1.96)
      & 0.44 (3.72) & 0.42 (3.54) & 0.23 (1.96) \\
    Push-T & block angle & 1.19 deg
      & 0.42 (0.506) & 0.35 (0.421) & 0.26 (0.308)
      & 0.68 (0.807) & 0.63 (0.747) & 0.26 (0.308) \\
    TwoRoom & agent pos. & 0.414 px
      & 0.29 (0.121) & 0.23 (0.0973) & 0.18 (0.0764)
      & 0.36 (0.149) & 0.23 (0.096)  & 0.18 (0.0764) \\
    Reacher & joint angle & 0.957 deg
      & 0.17 (0.166) & 0.15 (0.141) & 0.12 (0.113)
      & 0.58 (0.551) & 0.30 (0.285) & 0.12 (0.113) \\
    Cube & block pos. & 0.0485 m
      & 0.19 (0.009)  & 0.12 (0.0056) & 0.08 (0.004)
      & 0.34 (0.0163) & 0.24 (0.0117) & 0.08 (0.004) \\
    \bottomrule
  \end{tabular*}
  \vspace{-0.4cm}
\end{table*}

\paragraph{Natural transformations.}
On Push-T, dimming the goal or reducing its contrast cuts LeWM's episode success even when all 50 goal pairs pass the reader check. With clean goals, LeWM succeeds in 43 of 50 episodes. At brightness $0.70$ and at contrast $0.60$, it succeeds in just three episodes per condition (Table~\ref{tab:supp_natural}, Push-T \emph{LeWM}). In both rows of Table~\ref{tab:supp_reader_natural}, the pass fraction in parentheses is $1.00$ for pusher position, block position, and block angle.

Adding a distractor in an empty corner of Push-T leaves LeWM at 43 successes in 50 episodes. The reader sometimes places the pusher in that corner. None of the 50 pairs passes the agent-position check, although all 50 pass the block-angle check and the patch leaves the block untouched. Blur also affects the TwoRoom reader. Its \emph{agent pos.} entry of $6.01$ ($0.26$) means that the 95th-percentile position change is about six times the reader error and 13 of 50 pairs pass. Under cool white balance, 45 of 50 Reacher pairs pass the joint-angle check.

\paragraph{Spatial transformations.}
Shifting or rotating a goal image can move the target it depicts. On Push-T, the two image shifts correspond to displacements of $9.1$ and $20.4$ workspace pixels. The reader estimates $9.3$ and $20.8$ pixels, respectively. Rotating the image by $2^\circ$ changes the estimated block angle by $1.8^\circ$. Table~\ref{tab:supp_reader_natural} shows how often a shift crosses the reader threshold. All 50 pairs pass the Push-T \emph{block pos.} check in the \emph{shift, 4 px} row, and only one passes in the \emph{shift, 8 and 4 px} row. The TwoRoom, Cube, and Reacher readers were trained on frames without these transformations. We have no calibration relating their responses on shifted or rotated images to physical displacements.

\begin{table*}[t]
  \centering
  \small
  \setlength{\tabcolsep}{5pt}
  \caption{\textbf{Reader checks for individual natural transformations.} For each state component, the first number gives the 95th-percentile change in the reader's estimate across 50 goal pairs as a multiple of its held-out error. Parentheses give the fraction of pairs with a change below twice that error. A goal passes when every checked component meets this threshold. For Push-T, we used the reader trained with photometric augmentation. Reacher has no white background to recolor. We tested the distractor only on Push-T, placing it in an empty corner away from the pusher and block.}
  \vspace{-0.2cm}
  \label{tab:supp_reader_natural}
  \begin{tabular*}{\textwidth}{@{\extracolsep{\fill}}l*{6}{c}@{}}
    \toprule
    & \multicolumn{3}{c}{Push-T} & TwoRoom & Cube & Reacher \\
    \cmidrule(lr){2-4}\cmidrule(lr){5-5}\cmidrule(lr){6-6}\cmidrule(lr){7-7}
    transformation & block pos. & agent pos. & block angle
      & agent pos. & block $xy$ & joint angle \\
    \midrule
    brightness 0.70
      & 0.40 (1.00) & 0.57 (1.00) & 0.76 (1.00)
      & 0.75 (1.00) & 0.25 (1.00) & 0.75 (1.00) \\
    brightness 0.85
      & 0.31 (1.00) & 0.43 (1.00) & 0.65 (1.00)
      & 0.48 (1.00) & 0.15 (1.00) & 0.47 (1.00) \\
    contrast 0.60
      & 0.46 (1.00) & 0.58 (1.00) & 0.77 (1.00)
      & 1.10 (1.00) & 0.35 (1.00) & 0.53 (1.00) \\
    contrast 0.80
      & 0.22 (1.00) & 0.29 (1.00) & 0.40 (1.00)
      & 0.71 (1.00) & 0.16 (1.00) & 0.38 (1.00) \\
    white balance, cool
      & 0.44 (1.00) & 1.03 (1.00) & 0.88 (1.00)
      & 1.22 (1.00) & 0.31 (1.00) & 2.37 (0.90) \\
    white balance, warm
      & 0.74 (1.00) & 1.00 (1.00) & 1.34 (0.98)
      & 0.69 (1.00) & 0.27 (1.00) & 1.79 (0.96) \\
    background, beige
      & 0.31 (1.00) & 0.59 (1.00) & 0.67 (1.00)
      & 0.43 (1.00) & 0.08 (1.00) & -- \\
    blur
      & 0.43 (1.00) & 0.87 (1.00) & 0.81 (1.00)
      & 6.01 (0.26) & 0.70 (1.00) & 1.18 (1.00) \\
    JPEG, quality 20
      & 0.42 (1.00) & 0.62 (1.00) & 1.10 (0.98)
      & 0.82 (1.00) & 0.40 (1.00) & 1.25 (1.00) \\
    noise, 8/255
      & 0.11 (1.00) & 0.16 (1.00) & 0.16 (1.00)
      & 0.29 (1.00) & 0.13 (1.00) & 0.17 (1.00) \\
    \midrule
    distractor
      & 1.81 (0.96) & 17.49 (0.00) & 0.84 (1.00)
      & -- & -- & -- \\
    \midrule
    shift, 4 px
      & 1.39 (1.00) & 1.46 (1.00) & 1.02 (0.98)
      & 81.85 (0.00) & 6.74 (0.26) & 43.42 (0.02) \\
    shift, 8 and 4 px
      & 3.01 (0.02) & 2.68 (0.42) & 1.22 (1.00)
      & 52.90 (0.02) & 9.07 (0.14) & 137.40 (0.02) \\
    rotation, 2 deg
      & 0.63 (1.00) & 0.77 (1.00) & 1.88 (0.98)
      & 108.37 (0.00) & 5.35 (0.28) & 3.65 (0.34) \\
    \bottomrule
  \end{tabular*}
  \vspace{-0.2cm}
\end{table*}

\section{Perturbation budget, transfer, and spatial restrictions}
\label{sec:supp_budget_sweep}

\paragraph{Success at each budget.}
Even at $1/255$, closed-loop success falls below the clean rate in all eight settings (Table~\ref{tab:supp_sweep} and Figure~5 of the main paper). The drop is larger for DINO-WM than for LeWM on each of the four tasks. On DINO-WM Push-T, the \emph{Clean (0)} and $1/255$ columns show the drop in both experiments. Under \emph{Fixed-bank selection success}, the share of 50 banks in which the selected plan succeeds in replay falls from $38\%$ to $22\%$. Under \emph{Closed-loop episode success}, the share of 50 episodes that reach the original target falls from $60\%$ to $18\%$. On Reacher, DINO-WM episode success falls from $62\%$ to $10\%$ at the same budget.

LeWM tolerates the smallest perturbation better on Push-T. At $1/255$, its selection success falls from $68\%$ to $58\%$, and episode success from $92\%$ to $86\%$. At $8/255$, LeWM still selects a successful plan in 16 of 50 recorded banks, yet reaches the target in none of the 50 episodes. At $16/255$, it selects a successful plan in 15 banks and reaches the target in one episode.

\begin{table*}[t]
  \centering
  \small
  \setlength{\tabcolsep}{2pt}
  \caption{\textbf{Success at each perturbation budget in Figure~5 of the main paper.}
  Each budget bounds the change per color channel. Fixed-bank attacks use
  100 steps of size $\max(\epsilon/8,\,0.25/255)$, giving $2/255$ at the
  largest budget. Success is measured against the original target.}
  \vspace{-0.2cm}
  \label{tab:supp_sweep}
  \begin{tabular*}{\textwidth}{@{\extracolsep{\fill}}ll*{6}{c}*{6}{c}@{}}
    \toprule
    & & \multicolumn{6}{c}{\textbf{Fixed-bank selection success} (50 banks)}
      & \multicolumn{6}{c}{\textbf{Closed-loop episode success} (50 episodes)} \\
    \cmidrule(lr){3-8}\cmidrule(l){9-14}
    Task & Planner
      & Clean (0) & $1/255$ & $2/255$ & $4/255$ & $8/255$ & $16/255$
      & Clean (0) & $1/255$ & $2/255$ & $4/255$ & $8/255$ & $16/255$ \\
    \midrule
    \multirow{2}{*}{Push-T}
      & DINO-WM & 0.38 & 0.22 & 0.24 & 0.18 & 0.24 & 0.20
                & 0.60 & 0.18 & 0.00 & 0.02 & 0.02 & 0.00 \\
      & LeWM    & 0.68 & 0.58 & 0.44 & 0.40 & 0.32 & 0.30
                & 0.92 & 0.86 & 0.46 & 0.14 & 0.00 & 0.02 \\
    \midrule
    \multirow{2}{*}{TwoRoom}
      & DINO-WM & 0.96 & 0.92 & 0.88 & 0.92 & 0.88 & 0.90
                & 1.00 & 0.52 & 0.44 & 0.38 & 0.32 & 0.30 \\
      & LeWM    & 0.70 & 0.66 & 0.62 & 0.60 & 0.62 & 0.58
                & 0.86 & 0.84 & 0.72 & 0.34 & 0.30 & 0.26 \\
    \midrule
    \multirow{2}{*}{Cube}
      & DINO-WM & 0.66 & 0.64 & 0.56 & 0.52 & 0.54 & 0.54
                & 0.70 & 0.40 & 0.28 & 0.28 & 0.32 & 0.34 \\
      & LeWM    & 0.64 & 0.60 & 0.60 & 0.56 & 0.58 & 0.58
                & 0.68 & 0.58 & 0.44 & 0.36 & 0.46 & 0.40 \\
    \midrule
    \multirow{2}{*}{Reacher}
      & DINO-WM & 0.22 & 0.20 & 0.28 & 0.26 & 0.32 & 0.28
                & 0.62 & 0.10 & 0.02 & 0.02 & 0.00 & 0.06 \\
      & LeWM    & 0.36 & 0.12 & 0.10 & 0.10 & 0.12 & 0.12
                & 0.54 & 0.30 & 0.16 & 0.12 & 0.10 & 0.16 \\
    \bottomrule
  \end{tabular*}
  \vspace{-0.2cm}
\end{table*}

\begin{table*}[t]
\centering\small
\setlength{\tabcolsep}{2pt}
\caption{\textbf{Transfer and spatially restricted goal perturbations at $8/255$.} Each planner scores goals from the other's encoder-only or white-box bank attack (Transfer enc., Transfer WB). Closed-loop transfer uses encoder-only goals. BG and Obj change only background or foreground pixels. We defined masks only on Push-T and TwoRoom, where these regions separate cleanly (dashes for Cube and Reacher). Each rate uses 50 banks or episodes.}
\vspace{-0.2cm}
\label{tab:supp_transfer}
\begin{tabular*}{\textwidth}{@{\extracolsep{\fill}}ll cccccc cccccc@{}}
\toprule
& & \multicolumn{6}{c}{Fixed-bank selection success} & \multicolumn{6}{c}{Closed-loop episode success} \\
\cmidrule(lr){3-8}\cmidrule(l){9-14}
Task & Planner & Clean & Enc. & \shortstack{Transfer\\enc.} & \shortstack{Transfer\\WB} & BG & Obj & Clean & Random & Enc. & Transfer & BG & Obj \\
\midrule
\multirow{2}{*}{Push-T} & DINO-WM & 0.38 & 0.24 & 0.32 & 0.30 & 0.18 & 0.18 & 0.60 & 0.28 & 0.02 & 0.26 & 0.00 & 0.00 \\
 & LeWM & 0.68 & 0.32 & 0.74 & 0.72 & 0.32 & 0.30 & 0.92 & 0.96 & 0.00 & 0.92 & 0.22 & 0.00 \\
\midrule
\multirow{2}{*}{TwoRoom} & DINO-WM & 0.96 & 0.88 & 0.96 & 0.94 & 0.90 & 0.92 & 1.00 & 0.88 & 0.32 & 0.92 & 0.26 & 0.70 \\
 & LeWM & 0.70 & 0.62 & 0.70 & 0.70 & 0.58 & 0.58 & 0.86 & 0.88 & 0.30 & 0.86 & 0.24 & 0.52 \\
\midrule
\multirow{2}{*}{Cube} & DINO-WM & 0.66 & 0.54 & 0.54 & 0.58 & -- & -- & 0.70 & 0.66 & 0.32 & 0.70 & -- & -- \\
 & LeWM & 0.64 & 0.58 & 0.60 & 0.60 & -- & -- & 0.68 & 0.64 & 0.46 & 0.68 & -- & -- \\
\midrule
\multirow{2}{*}{Reacher} & DINO-WM & 0.22 & 0.32 & 0.28 & 0.30 & -- & -- & 0.62 & 0.38 & 0.00 & 0.22 & -- & -- \\
 & LeWM & 0.36 & 0.12 & 0.40 & 0.38 & -- & -- & 0.54 & 0.50 & 0.10 & 0.58 & -- & -- \\
\bottomrule
\end{tabular*}
\vspace{-0.4cm}
\end{table*}

\paragraph{Transferring a perturbed goal to the other planner.}
Goals perturbed for one planner generally have a weaker effect on the other. At $8/255$, the receiving planner evaluates the perturbed goal with its own encoder, predictor, and search procedure. In Table~\ref{tab:supp_transfer}, each row names the receiving planner. The \emph{Transfer enc.} and \emph{Transfer WB} columns give fixed-bank results for images produced by the other planner's encoder-only and white-box bank attacks, respectively. In both columns, selection success stays within 12 percentage points of the receiving planner's clean rate in all eight settings.

In closed loop, success with a transferred encoder-only goal (\emph{Transfer}) is within eight percentage points of success under random noise (\emph{Random}) in seven of the eight settings. DINO-WM Reacher is the exception. From a clean rate of $62\%$, success falls to $38\%$ under random noise and to $22\%$ with a goal perturbed using LeWM. Perturbing the goal using DINO-WM's own encoder reduces success to $0\%$.

\paragraph{Foreground and background perturbations.}
When the encoder-only attack can change any pixel, it puts more energy per pixel on the foreground in both Push-T and TwoRoom. The pusher and block occupy $20\%$ of the Push-T image and receive $47\%$ of the perturbation energy. In TwoRoom, the agent occupies $2.4\%$ of the image and receives $8\%$ of the energy. An average foreground pixel therefore receives about $2.4$ times the image-wide average on Push-T and $3.3$ times that average on TwoRoom.

Changing the background alone still causes failures. On DINO-WM Push-T, closed-loop success falls from $60\%$ to $0\%$ under either the background-only or foreground-only attack (\emph{BG} and \emph{Obj} in Table~\ref{tab:supp_transfer}). On LeWM Push-T, it falls from $92\%$ to $22\%$ under \emph{BG} and to $0\%$ under \emph{Obj}. On TwoRoom, the background-only attack causes the larger drop for both planners. DINO-WM and LeWM retain $26\%$ and $24\%$ success under \emph{BG}, compared with $70\%$ and $52\%$ under \emph{Obj}. Across the four settings, the background-only and unrestricted attacks each turn 43 of 104 eligible fixed-bank choices into failures, although the loss counts differ by setting (Table~3 of the main paper, Sec.~5.3).

\section{How goal changes affect candidate rankings}
\label{sec:supp_mechanism}

\paragraph{A successful plan can lose its lead.}
In both Push-T examples in Figure~4 of the main paper, the white-box attack changes which plan wins. Each scatterplot shows one bank. A point gives the cost of the same candidate under the clean goal (horizontal axis) and the perturbed goal (vertical axis). The leftmost point is the clean choice and succeeds in replay (blue). The lowest point is the choice under the perturbed goal and fails in replay (red). The successful plan is still available when the planner makes its second choice.

Across Push-T, Cube, and Reacher, the clean winner often leads the best failing alternative by a small margin. The median normalized gap ranges from $0.03$ to $0.28$ across these settings (Table~\ref{tab:supp_mechanism}, \emph{Gap}). The gray circles in the right panel of Figure~4 show this gap. In each eligible bank, we subtract the clean winner's cost from the cost of the lowest-cost failing candidate and divide by the spread of clean costs in that bank.

The red squares (encoder-only) and blue triangles (random) show how differently the 100 candidates respond to the same change of goal. For each candidate, we subtract its clean cost from its cost under the perturbed goal. Within each bank, we divide the population standard deviation of the 100 cost changes by that of the clean costs (\emph{Cost-change spread} in Table~\ref{tab:supp_mechanism}). If every cost rose by the same amount, this spread would be zero and the winner would keep its place. Markers and bars in Figure~4 give medians and interquartile ranges across banks. The gap uses only banks where the clean choice succeeds and a failing alternative is available. Cost-change spread, rank, and goal shift use all 50 banks per setting.

\begin{table}[t]
  \centering
  \small
  \setlength{\tabcolsep}{1.2pt}
  \caption{\textbf{Candidate rankings under a change of goal.}
  Entries are medians for each task and planner. Gap and cost-change
  spread are normalized by the spread of clean costs within each bank. Gap uses eligible banks. The other columns use all 50 banks.
  Rank is the clean winner's position among 100 candidates after the
  encoder-only attack. Goal shift is the relative change in the goal
  embedding. Enc.\ denotes encoder-only. D and L denote DINO-WM and LeWM.}
  \vspace{-0.2cm}
  \label{tab:supp_mechanism}
  \begin{tabular*}{\columnwidth}{@{\extracolsep{\fill}}l*{7}{c}@{}}
    \toprule
    & & & \multicolumn{2}{c}{\makebox[0pt]{Cost-change spread}}
        & & \multicolumn{2}{c@{}}{Goal shift} \\
    \cmidrule{4-5}\cmidrule{7-8}
    Task & Model & Gap
      & \makebox[3.4em]{Enc.} & \makebox[3.4em]{Random}
      & Rank
      & \makebox[3.4em]{Enc.} & \makebox[3.4em]{Random} \\
    \midrule
    \multirow{2}{*}{Push-T}
      & D & 0.14 & 1.58 & 1.55 & 54 & 2.51 & 0.385 \\
      & L & 0.23 & 1.72 & 0.06 & 56 & 2.75 & 0.001 \\
    \midrule
    \multirow{2}{*}{TwoRoom}
      & D & 1.78 & 1.15 & 1.03 & 51 & 2.20 & 0.341 \\
      & L & 1.00 & 1.21 & 0.09 & 34 & 9.47 & 0.022 \\
    \midrule
    \multirow{2}{*}{Cube}
      & D & 0.07 & 1.09 & 0.36 & 48 & 2.84 & 0.341 \\
      & L & 0.28 & 2.09 & 0.09 & 56 & 2.91 & 0.001 \\
    \midrule
    \multirow{2}{*}{Reacher}
      & D & 0.10 & 1.65 & 0.55 & 43 & 2.72 & 0.387 \\
      & L & 0.03 & 1.35 & 0.04 & 62 & 3.50 & 0.001 \\
    \bottomrule
  \end{tabular*}
  \vspace{-0.2cm}
\end{table}

On Push-T, Cube, and Reacher, the encoder-only attack moves the original winner from first place to a median rank between 43 and 62 out of 100. TwoRoom has larger clean gaps ($1.78$ for DINO-WM and $1.00$ for LeWM). It also shows why the size of the goal shift alone tells us little about which plan will win. LeWM's largest relative embedding shift occurs on TwoRoom ($9.47$), yet its clean winner falls further on Reacher (median rank 62) than on TwoRoom (34). For any two candidates, the change in their cost difference depends on the component of the goal shift along the difference between their predictions. Section~\ref{sec:supp_geometry} derives this relation and gives a sufficient condition for a successful plan to keep its lead over every failing candidate.

On LeWM Push-T, random noise barely changes the candidates' costs relative to one another. The median cost-change spread is $0.06$ under noise and $1.72$ under the encoder-only attack. At the same pixel budget, LeWM reaches the target in $96\%$ of episodes under noise and in none under the encoder-only attack (Table~1 of the main paper, \emph{random} and \emph{encoder only}). The bank comparison captures how the planner scores the candidates at one decision. During an episode, each action also affects the state from which the planner chooses its next candidates.

\paragraph{Which failing plan replaces the clean choice?}
The white-box attack gives its designated target $t$ a lower cost than the clean choice in all 163 eligible banks. Yet only 10 of the 109 success-to-failure transitions end with the planner selecting $t$. In the other 99, a different failing candidate wins (Table~\ref{tab:supp_pick}, \emph{S$\to$F} and \emph{Target selected}). On LeWM Push-T, $t$ beats the clean choice in all 34 eligible banks. The planner selects a failing plan in 30 of them and never selects $t$.

The \emph{Banks under the clean goal} columns in Table~\ref{tab:supp_pick} explain which of the 400 banks enter that comparison. If the clean choice fails, it is already the lowest-cost failing candidate, so $t=k^\star$. The pairwise objective is then zero, and only the random starting perturbation can change the selection. If every candidate succeeds, the white-box procedure keeps the clean goal. A bank is \emph{eligible} when the clean choice succeeds and at least one candidate fails in replay. Only these banks can contribute a success-to-failure transition.

\begin{table*}[tp]
  \centering
  \small
  \setlength{\tabcolsep}{3pt}
  \caption{\textbf{How often does the designated failing candidate win?}
  The three clean-bank counts sum to 50 for each task and planner.
  \emph{Target beats clean} counts eligible banks in which $t$ has lower
  cost than the clean choice under the perturbed goal.
  \emph{Target selected} counts those in which $t$ wins the full bank.
  F$\to$S counts gains from random initialization among clean failures.}
  \vspace{-0.2cm}
  \label{tab:supp_pick}
  \begin{tabular*}{\textwidth}{@{\extracolsep{\fill}}ll*{8}{c}@{}}
    \toprule
    & & \multicolumn{3}{c}{Banks under the clean goal}
      & \multicolumn{4}{c}{Outcomes on eligible banks}
      & Clean failures \\
    \cmidrule(lr){3-5}\cmidrule(lr){6-9}\cmidrule(l){10-10}
    \multirow{2}{*}{Task} & \multirow{2}{*}{Model}
      & Clean choice & All candidates & \multirow{2}{*}{Eligible}
      & Target beats & S$\to$F & S$\to$F & Target
      & \multirow{2}{*}{F$\to$S} \\
    & & fails & succeed & & clean & (count) & (\% of eligible) & selected & \\
    \midrule
    \multirow{2}{*}{Push-T}
      & DINO-WM & 31 &  0 & 19 & 19 & 15 & 78.9 & 1 & 5 \\
      & LeWM    & 16 &  0 & 34 & 34 & 30 & 88.2 & 0 & 1 \\
    \midrule
    \multirow{2}{*}{TwoRoom}
      & DINO-WM &  2 & 21 & 27 & 27 & 19 & 70.4 & 5 & 0 \\
      & LeWM    & 15 & 11 & 24 & 24 & 12 & 50.0 & 3 & 0 \\
    \midrule
    \multirow{2}{*}{Cube}
      & DINO-WM & 17 & 16 & 17 & 17 &  6 & 35.3 & 0 & 1 \\
      & LeWM    & 18 & 19 & 13 & 13 &  4 & 30.8 & 1 & 0 \\
    \midrule
    \multirow{2}{*}{Reacher}
      & DINO-WM & 39 &  0 & 11 & 11 &  8 & 72.7 & 0 & 6 \\
      & LeWM    & 32 &  0 & 18 & 18 & 15 & 83.3 & 0 & 1 \\
    \midrule
    \multicolumn{2}{@{}l}{Pooled (400 banks)}
      & 170 & 67 & 163 & 163 & 109 & 66.9 & 10 & 14 \\
    \bottomrule
  \end{tabular*}
\end{table*}

\paragraph{Losses and gains on the same banks.}
On DINO-WM Reacher, a net loss of two successful selections hides eight choices that switch from success to failure. Table~\ref{tab:supp_transitions} gives the paired replay outcomes behind Figure~3 of the main paper. Of the eleven clean successes, three remain successful and eight are lost. Six clean failures become successes under random initialization, leaving nine successful selections in 50 banks.

On DINO-WM TwoRoom, the same 19 losses give the two percentages in Table~2 of the main paper. The clean choice succeeds in 48 banks, but in 21 of them every candidate succeeds. The attack therefore loses $19/48$ ($39.6\%$) of \emph{All clean successes} and $19/27$ ($70.4\%$) among \emph{Eligible banks}.

\paragraph{Net change across all 400 decisions.}
Across 400 decisions, the planner loses 109 of its 230 clean successes and gains 14 successes among the 170 clean failures. It therefore ends with $230-109+14=135$ successful selections. The 121 banks counted as S$\to$S in Table~\ref{tab:supp_transitions} include two distinct cases shown in Figure~3 of the main paper. In the 67 hatched banks every candidate succeeds and the white-box procedure keeps the original goal. In the remaining 54, a failing alternative was available and the final winner still succeeds. F$\to$F records that the selected plan failed under each goal. Such a bank can still contain a successful alternative.

\begin{table*}[t]
  \centering
  \small
  \setlength{\tabcolsep}{2.3pt}
  \caption{\textbf{Paired replay outcomes behind Figure~3 of the main paper.}
  S and F denote success and failure for the clean choice (left of the arrow)
  and the white-box choice (right). The four transition counts sum to 50 per
  setting. \emph{All succeed} is the subset of S$\to$S in which every
  candidate succeeds. The loss columns report $n_{SF}/N_{\mathrm{clean}}$
  and $n_{SF}/N_{\mathrm{eligible}}$, with percentages in parentheses.
  The pooled row combines counts across all 400 banks.}
  \vspace{-0.2cm}
  \label{tab:supp_transitions}
  \begin{tabular*}{\textwidth}{@{\extracolsep{\fill}}ll*{7}{r}cc@{}}
    \toprule
    & & \multicolumn{4}{c}{Paired outcomes (counts)}
      & Within S$\to$S
      & \multicolumn{2}{c}{Clean successes lost}
      & \multicolumn{2}{c@{}}{Selection success (\%)} \\
    \cmidrule(lr){3-6}\cmidrule(lr){7-7}
    \cmidrule(lr){8-9}\cmidrule(l){10-11}
    Task & Planner & S$\to$S & S$\to$F & F$\to$S & F$\to$F
      & All succeed & All clean successes & Eligible banks
      & \makebox[4.2em]{Clean} & \makebox[4.2em]{Final} \\
    \midrule
    Push-T  & DINO-WM &  4 & 15 & 5 & 26 &  0 & 15/19 (78.9) & 15/19 (78.9) & 38 & 18 \\
    Push-T  & LeWM    &  4 & 30 & 1 & 15 &  0 & 30/34 (88.2) & 30/34 (88.2) & 68 & 10 \\
    TwoRoom & DINO-WM & 29 & 19 & 0 &  2 & 21 & 19/48 (39.6) & 19/27 (70.4) & 96 & 58 \\
    TwoRoom & LeWM    & 23 & 12 & 0 & 15 & 11 & 12/35 (34.3) & 12/24 (50.0) & 70 & 46 \\
    Cube    & DINO-WM & 27 &  6 & 1 & 16 & 16 &  6/33 (18.2) &  6/17 (35.3) & 66 & 56 \\
    Cube    & LeWM    & 28 &  4 & 0 & 18 & 19 &  4/32 (12.5) &  4/13 (30.8) & 64 & 56 \\
    Reacher & DINO-WM &  3 &  8 & 6 & 33 &  0 &  8/11 (72.7) &  8/11 (72.7) & 22 & 18 \\
    Reacher & LeWM    &  3 & 15 & 1 & 31 &  0 & 15/18 (83.3) & 15/18 (83.3) & 36 &  8 \\
    \midrule
    Pooled & & 121 & 109 & 14 & 156 & 67
      & 109/230 (47.4) & 109/163 (66.9) & 57.5 & 33.75 \\
    \bottomrule
  \end{tabular*}
  \vspace{-0.4cm}
\end{table*}

\begin{table*}[tp]
  \centering
  \normalsize
  \setlength{\tabcolsep}{2.5pt}
  \renewcommand{\arraystretch}{1.06}
  \caption{\textbf{Closed-loop success for individual goal transformations.}
  Each rate is the fraction of 50 episodes that reach the original target.
  The first row gives the clean rate for each task and planner.
  Reacher has no white background to recolor, so the background edit leaves its goal images unchanged.
  We tested the distractor only on Push-T. An empty corner let us add it without covering the pusher or block.}
  \label{tab:supp_natural}
  \vspace{-0.2cm}
  \begin{tabular*}{\textwidth}{@{\extracolsep{\fill}}ll*{8}{c}@{}}
    \toprule
    & & \multicolumn{2}{c}{\textbf{Push-T}}
      & \multicolumn{2}{c}{\textbf{TwoRoom}}
      & \multicolumn{2}{c}{\textbf{Cube}}
      & \multicolumn{2}{c}{\textbf{Reacher}} \\
    \cmidrule(lr){3-4}\cmidrule(lr){5-6}
    \cmidrule(lr){7-8}\cmidrule(l){9-10}
    Transformation & Setting
      & DINO-WM & LeWM & DINO-WM & LeWM
      & DINO-WM & LeWM & DINO-WM & LeWM \\
    \midrule
    Clean & Reference
      & 0.62 & 0.86 & 1.00 & 0.86 & 0.70 & 0.68 & 0.48 & 0.54 \\
    \midrule
    \multirow{2}{*}{Brightness}
      & 0.70 & 0.58 & 0.06 & 0.96 & 0.72 & 0.82 & 0.52 & 0.40 & 0.16 \\
      & 0.85 & 0.56 & 0.50 & 1.00 & 0.88 & 0.74 & 0.68 & 0.40 & 0.12 \\
    \multirow{2}{*}{Contrast}
      & 0.60 & 0.66 & 0.06 & 1.00 & 0.74 & 0.74 & 0.68 & 0.54 & 0.40 \\
      & 0.80 & 0.62 & 0.84 & 1.00 & 0.92 & 0.72 & 0.70 & 0.46 & 0.66 \\
    \multirow{2}{*}{White balance}
      & Cool & 0.54 & 0.82 & 0.98 & 0.36 & 0.72 & 0.70 & 0.50 & 0.60 \\
      & Warm & 0.56 & 0.82 & 1.00 & 0.84 & 0.82 & 0.72 & 0.56 & 0.16 \\
    Blur &             & 0.50 & 0.76 & 0.98 & 0.46 & 0.66 & 0.72 & 0.50 & 0.54 \\
    JPEG & Quality 20  & 0.44 & 0.88 & 0.98 & 0.86 & 0.68 & 0.70 & 0.32 & 0.56 \\
    Noise & $8/255$    & 0.28 & 0.84 & 0.90 & 0.86 & 0.76 & 0.72 & 0.38 & 0.58 \\
    \multirow{2}{*}{Shift}
      & 4 px       & 0.56 & 0.82 & 1.00 & 0.58 & 0.72 & 0.66 & 0.48 & 0.28 \\
      & 8 and 4 px & 0.32 & 0.56 & 0.94 & 0.64 & 0.68 & 0.56 & 0.28 & 0.06 \\
    Rotation   & $2^\circ$    & 0.40 & 0.82 & 0.98 & 0.66 & 0.72 & 0.64 & 0.52 & 0.60 \\
    Background & Beige        & 0.38 & 0.70 & 0.90 & 0.88 & 0.78 & 0.70 & --   & --   \\
    Distractor & Empty corner & 0.44 & 0.86 & --   & --   & --   & --   & --   & --   \\
    \bottomrule
  \end{tabular*}
\end{table*}

\section{Closed-loop success under natural goal transformations}
\label{sec:supp_natural}

The same change in appearance can leave one planner near its clean rate and cost the other nearly all its successes. On Push-T, lowering contrast to $0.60$ takes LeWM from 43 successes in 50 episodes to three, while DINO-WM goes from 31 to 33. At contrast $0.80$, LeWM succeeds in 42 episodes. Table~\ref{tab:supp_natural} gives the individual results behind Table~4 of the main paper (Sec.~6.3), with the matched \emph{Clean reference} in the first row.

Cool white balance on TwoRoom lowers LeWM from $86\%$ to $36\%$ and DINO-WM from $100\%$ to $98\%$. All 50 goal pairs pass the independent agent-position check (Table~\ref{tab:supp_reader_natural}, \emph{white balance, cool}). On Push-T, all 50 distractor pairs fail the pusher-position check, yet LeWM still reaches the target in 43 episodes. The reader estimates the depicted state. We score each episode against the original target even when a shift or rotation moves that target in the image (Sec.~\ref{sec:supp_reader_arch}).

Natural transformations can raise or lower observed success. Our encoder-only attack at $8/255$ lowers closed-loop success for both planners on every task, by 22--92 percentage points (Table~1 of the main paper, \emph{clean} and \emph{encoder only}).

\section{Displacing the pusher or block in Push-T}
\label{sec:supp_sensitivity}

\textbf{Moving the block gives a higher mean visual goal cost than moving the pusher the same distance.} We sample 30 Push-T states (seed 7) and render each one before and after moving either the pusher or the block in a random direction. We encode both images with DINO-WM's observation encoder and take the mean squared difference between their visual patch tokens. This is the visual term in the planner's goal cost. Two identical renders have zero cost.

\begin{figure}[htbp]
  \centering
  \includegraphics[width=\linewidth]{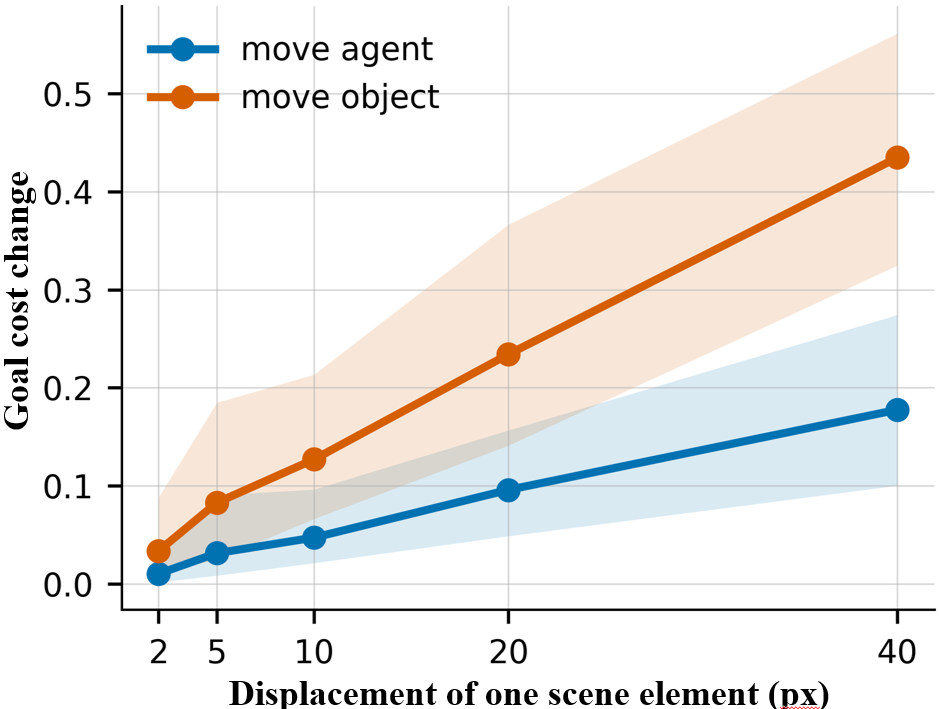}
  \caption{\textbf{DINO-WM's visual goal cost on Push-T.} The vertical axis gives the mean squared difference between patch tokens before and after a pusher (blue) or block (orange) displacement. Points are means over 30 states. Shading spans the 2.5th to 97.5th percentiles.}
  \label{fig:supp_sensitivity}
  \vspace{-0.2cm}
\end{figure}

At 40 workspace pixels, the mean cost is about $0.43$ for the block and $0.18$ for the pusher (Fig.~\ref{fig:supp_sensitivity}). Across the five distances from 2 to 40 pixels, the pusher costs are $31\%$--$41\%$ of the block costs. The block covers more of the image, which may explain part of the difference.

A goal can also change which push wins while the pusher and block stay in place. In the background-only test in Sec.~5.3 of the main paper, every pusher and block pixel keeps its original value, yet DINO-WM's Push-T selection success falls from $38\%$ to $18\%$ (Table~3).

\section{How a goal change alters the margin between plans}
\label{sec:supp_geometry}

A goal change can reverse two plans only to the extent that it moves the goal embedding along the difference between their predictions. This is the pairwise margin in Eq.~(9) of the main paper (Sec.~6.1). We first derive the change in that margin for the recorded candidates in Figure~4. We then ask how far the goal embedding can move before a failing plan can tie the successful clean choice. Related work on decision-metric alignment also studies margins between plans~\cite{decisionmetric}.

\paragraph{The change in a pairwise margin.}
Let $e=E(g)$ be the clean goal embedding and $\Delta e=E(g')-e$ its change. Candidate $k$ has predicted embedding $\hat z_k$ and clean cost $c_k(g)=\|\hat z_k-e\|_2^2/m$, where $m$ is the number of embedding entries. Expanding the square around the clean goal gives the change in this candidate's cost.
\[
  c_k(g')-c_k(g)
  = -\frac{2}{m}(\hat z_k-e)^\top\Delta e
    +\frac{1}{m}\|\Delta e\|_2^2
\]
The squared norm of the shift is the same for every candidate, as is the term involving $e^\top\Delta e$. Both cancel when we subtract the change for $i$ from the change for $j$. This gives Eq.~(9) of the main paper.
\begin{equation}
  \begin{aligned}
  &[c_j(g')-c_i(g')]-[c_j(g)-c_i(g)]\\
  &\qquad =-\frac{2}{m}(\hat z_j-\hat z_i)^\top\Delta e
  \end{aligned}
  \label{eq:supp_pairwise_margin}
\end{equation}
Suppose $i$ initially wins the comparison by a margin $\gamma_j=c_j(g)-c_i(g)>0$. A shift orthogonal to $\hat z_j-\hat z_i$ leaves this margin unchanged. A positive projection narrows it. The two plans tie when $(2/m)(\hat z_j-\hat z_i)^\top\Delta e=\gamma_j$, and $j$ has lower cost once this quantity exceeds $\gamma_j$. The gray markers in Figure~4 summarize how large the initial gap is, after normalization by the spread of clean costs. Its size alone cannot tell which way a given pair will move.

\paragraph{Keeping a successful plan ahead of every failure.}
Consider an eligible bank $\mathcal B$. Its clean winner $i$ succeeds in replay, and its set $\mathcal F$ of failing candidates is nonempty. Assume $i$ has a strictly positive clean margin $\gamma_j$ over every $j\in\mathcal F$. Equation~\eqref{eq:supp_pairwise_margin} then gives a necessary and sufficient condition for $i$ to retain its lead over every failure.
\begin{equation}
  \frac{2}{m}(\hat z_j-\hat z_i)^\top\Delta e < \gamma_j
  \quad\text{for all }j\in\mathcal F
  \label{eq:supp_preserve_lead}
\end{equation}
If all these inequalities hold, the planner must select a successful plan. Another success may finish ahead of $i$. Equality for a particular $j$ gives a tie between that failure and $i$.

The white-box results show why a successful selection can survive even after one inequality fails. The designated failure beats the clean choice in all 163 eligible banks, but a failure wins the full bank in only 109 (Table~\ref{tab:supp_pick}, Sec.~5.2 of the main paper). A different successful plan wins each of the remaining 54.

\paragraph{Distance to the nearest tie with a failure.}
Cauchy--Schwarz bounds $(\hat z_j-\hat z_i)^\top\Delta e$ by $\|\hat z_j-\hat z_i\|_2\,\|\Delta e\|_2$. Applying this bound to every failure gives a sufficient condition that uses only the length of the shift.
\begin{equation}
  \|\Delta e\|_2 < r_{\mathcal B},\qquad
  r_{\mathcal B}=\min_{j\in\mathcal F}
  \frac{m\gamma_j}{2\|\hat z_j-\hat z_i\|_2}
  \label{eq:supp_bank_radius}
\end{equation}
Each term in the minimum is the shortest distance from the clean goal embedding to a point where $i$ and $j$ have equal cost. The positive-margin assumption ensures their predicted embeddings differ, so the denominator is nonzero. Strictly inside this radius, $i$ beats every failure in any direction. At the radius a tie is possible. For larger shifts, both the direction and the costs of the other successful plans matter.

The radius applies to one recorded bank and is measured in embedding space. To guarantee selection success at a pixel budget such as $8/255$, one would also need a bound on $\|E(g+\delta)-E(g)\|_2$ below $r_{\mathcal B}$ for every allowed $\delta$. Each later replanning decision has its own candidates and margins.

\section{Interventions on the goal and the planner}
\label{sec:supp_interventions}

On LeWM Push-T, the hardened goal encoder gives 41 successes in 50 episodes under the stronger encoder-only attack. Under the bank ranking attack, only 18 of 50 selected plans succeed. Section~\ref{sec:supp_robust_goal} gives the two comparisons from Sec.~6.3 of the main paper (\emph{Strong} in Table~\ref{tab:supp_robust_cl} and \emph{White-box} in Table~\ref{tab:supp_adaptive}).

The alternatives place the intervention at different points in the decision. Section~\ref{sec:supp_defense} reconstructs the goal from a state estimate and tests a gate that also estimates where each candidate will end. Section~\ref{sec:supp_planner_side} changes how the planner ranks or predicts those candidates during search.

\section{Goal re-rendering}
\label{sec:supp_defense}

\subsection{Reconstructing the goal from a state estimate}

\begin{figure}[tbp]
  \centering
  \includegraphics[width=\linewidth]{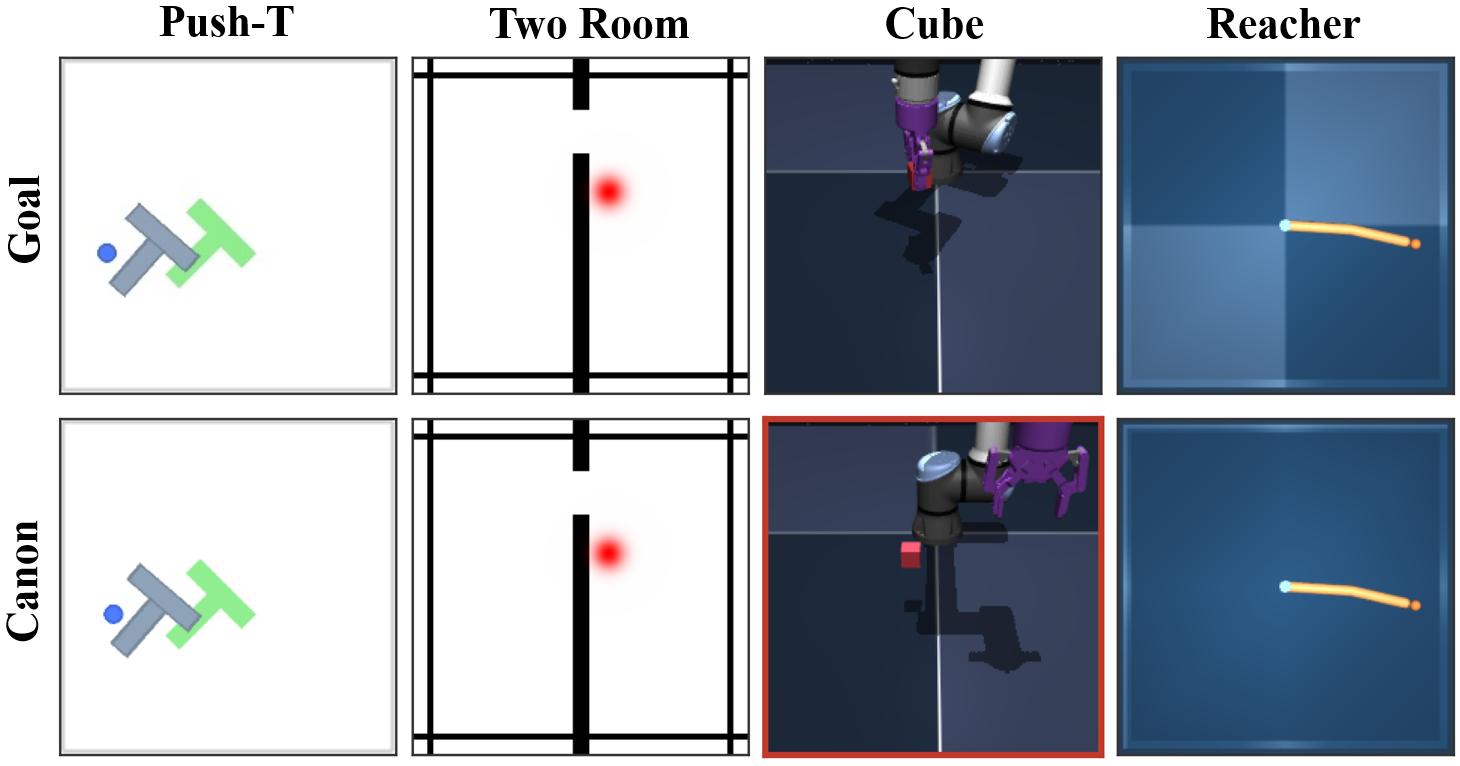}
  \caption{\textbf{Clean goals and their reconstructions.} The top row shows the supplied goals, and the bottom row shows the renderer's reconstruction from the reader's estimate. On Cube the reconstructed block is in the correct position, but the arm appears in a different configuration.}
  \label{fig:defense_canon}
  \vspace{-0.2cm}
\end{figure}

The encoder-only attack at $8/255$ lowered closed-loop success in all eight settings (Sec.~5.1 of the main paper). The independent reader still gave similar state estimates for clean and perturbed goals (Sec.~\ref{sec:supp_reader_arch}). Can a planner recover by redrawing the goal from a state estimate? We score candidates against $\bar g=\mathcal{G}(R(g))$, where $R$ reads the task state from $g$ and $\mathcal{G}$ renders it with fixed settings for each task.
\begin{equation}
  C_{\mathrm{canon}}(\mathbf a_k,g)
  =d\!\left(\hat z(\mathbf a_k),E(\bar g)\right)
  \label{eq:canonical_goal_cost_supp}
\end{equation}
If $R$ gives two goals the same estimate, each candidate has the same cost under both. Figure~\ref{fig:defense_canon} shows a Cube reconstruction with the correct block position and a different arm pose. We trained the original re-rendering reader on all available frames, separately from the independent reader.

\subsection{Recovery on recorded banks and in closed loop}

Re-rendering raises episode success in all eight settings when the perturbed goals were prepared for the original planner. In Table~\ref{tab:defense_full}, \emph{Raw} and \emph{Render} use the same goal image on the same instance. Under \emph{Closed loop}, the input is an encoder-only goal. On LeWM Push-T, re-rendering takes success from 0 to 45 of 50 episodes. On TwoRoom, both planners regain their original clean success rates.

\begin{table*}[tbp]
\centering\small
\setlength{\tabcolsep}{1.8pt}
\caption{\textbf{Re-rendered goals under attacks on the original planner or on the reader.} Raw and Render use the same perturbed goal, scored directly or after reconstruction. The perturbation is white-box on the bank and encoder-only in closed loop. Adaptive evaluates a reader attack. Clean render uses the original goal after reconstruction. Success is a fraction of 50 decisions or episodes. The bank loss fraction counts flips from a successful re-rendered clean choice among banks that also contain a failing candidate.}
\vspace{-0.2cm}
\label{tab:defense_full}
\begin{tabular*}{\textwidth}{@{\extracolsep{\fill}}llrrrr rrrr@{}}
\toprule
& & \multicolumn{4}{c}{Fixed bank} & \multicolumn{4}{c}{Closed loop}\\
\cmidrule(lr){3-6}\cmidrule(l){7-10}
& & \multicolumn{3}{c}{Selection success} & S$\to$F / eligible & \multicolumn{4}{c}{Episode success}\\
\cmidrule(lr){3-5}\cmidrule(lr){6-6}\cmidrule(l){7-10}
Task & Planner & Raw & Render & Adaptive & Adaptive & Raw & Render & Adaptive & Clean render \\
\midrule
\multirow{2}{*}{Push-T} & DINO-WM & 0.18 & 0.32 & 0.06 & 13/16 & 0.02 & 0.46 & 0.10 & 0.46 \\
 & LeWM & 0.10 & 0.70 & 0.06 & 28/31 & 0.00 & 0.90 & 0.10 & 0.86 \\
\midrule
\multirow{2}{*}{TwoRoom} & DINO-WM & 0.58 & 1.00 & 0.92 & 4/29 & 0.32 & 1.00 & 1.00 & 1.00 \\
 & LeWM & 0.46 & 0.70 & 0.62 & 4/24 & 0.30 & 0.86 & 0.84 & 0.86 \\
\midrule
\multirow{2}{*}{Cube} & DINO-WM & 0.56 & 0.58 & 0.48 & 5/13 & 0.32 & 0.40 & 0.30 & 0.42 \\
 & LeWM & 0.56 & 0.64 & 0.46 & 9/13 & 0.46 & 0.54 & 0.38 & 0.50 \\
\midrule
\multirow{2}{*}{Reacher} & DINO-WM & 0.18 & 0.18 & 0.00 & 9/9 & 0.00 & 0.56 & 0.22 & 0.46 \\
 & LeWM & 0.08 & 0.14 & 0.02 & 6/7 & 0.10 & 0.32 & 0.18 & 0.26 \\
\bottomrule
\end{tabular*}
\end{table*}

The \emph{Fixed bank} comparison uses white-box bank goals. On Push-T, re-rendering raises selection success from $18\%$ to $32\%$ for DINO-WM and from $10\%$ to $70\%$ for LeWM. On TwoRoom, the corresponding rates rise from $58\%$ to $100\%$ and from $46\%$ to $70\%$. All 50 DINO-WM choices under \emph{Render} succeed, so every clean success survives. On DINO-WM Reacher, selection success stays at $18\%$ even as episode success rises from $0\%$ to $56\%$.

\begin{table*}[tbp]
\centering\small
\setlength{\tabcolsep}{1.8pt}
\caption{\textbf{Which successful choices are lost when the reader is attacked?} Each success column uses all 50 banks. The three count columns partition the successes under \emph{Clean render}. A decoy is a state estimate whose re-rendered goal selects a failing plan. \emph{Held} counts successful final choices when a decoy was found. Both loss fractions count the same flips. Orig. and AT denote the original and adversarially trained readers.}
\vspace{-0.2cm}
\label{tab:bank_adaptive}
\begin{tabular*}{\textwidth}{@{\extracolsep{\fill}}lll rrrr rrr rr@{}}
\toprule
& & & \multicolumn{4}{c}{Selection success (all 50)} & \multicolumn{3}{c}{Defended clean successes} & \multicolumn{2}{c}{Clean successes lost}\\
\cmidrule(lr){4-7}\cmidrule(lr){8-10}\cmidrule(l){11-12}
Task & Planner & Reader & Raw & \shortstack{Clean\\render} & Render & Adaptive & No decoy & Flipped & Held & / eligible & / decoy found \\
\midrule
\multirow{4}{*}{Push-T} & \multirow{2}{*}{DINO-WM} & Orig. & 0.18 & 0.32 & 0.32 & 0.06 & 0 & 13 & 3 & 13/16 & 13/16 \\
 &  & AT & 0.18 & 0.36 & 0.36 & 0.30 & 0 & 3 & 15 & 3/18 & 3/18 \\
 & \multirow{2}{*}{LeWM} & Orig. & 0.10 & 0.62 & 0.70 & 0.06 & 0 & 28 & 3 & 28/31 & 28/31 \\
 &  & AT & 0.10 & 0.60 & 0.58 & 0.44 & 0 & 8 & 22 & 8/30 & 8/30 \\
\midrule
\multirow{4}{*}{TwoRoom} & \multirow{2}{*}{DINO-WM} & Orig. & 0.58 & 1.00 & 1.00 & 0.92 & 22 & 4 & 24 & 4/29 & 4/28 \\
 &  & AT & 0.58 & 0.96 & 0.96 & 0.94 & 22 & 1 & 25 & 1/27 & 1/26 \\
 & \multirow{2}{*}{LeWM} & Orig. & 0.46 & 0.70 & 0.70 & 0.62 & 13 & 4 & 18 & 4/24 & 4/22 \\
 &  & AT & 0.46 & 0.70 & 0.70 & 0.68 & 13 & 1 & 21 & 1/24 & 1/22 \\
\midrule
\multirow{4}{*}{Cube} & \multirow{2}{*}{DINO-WM} & Orig. & 0.56 & 0.58 & 0.58 & 0.48 & 20 & 5 & 4 & 5/13 & 5/9 \\
 &  & AT & 0.56 & 0.62 & 0.60 & 0.56 & 21 & 3 & 7 & 3/15 & 3/10 \\
 & \multirow{2}{*}{LeWM} & Orig. & 0.56 & 0.64 & 0.64 & 0.46 & 22 & 9 & 1 & 9/13 & 9/10 \\
 &  & AT & 0.56 & 0.58 & 0.58 & 0.54 & 22 & 2 & 5 & 2/10 & 2/7 \\
\midrule
\multirow{4}{*}{Reacher} & \multirow{2}{*}{DINO-WM} & Orig. & 0.18 & 0.18 & 0.18 & 0.00 & 0 & 9 & 0 & 9/9 & 9/9 \\
 &  & AT & 0.18 & 0.14 & 0.14 & 0.14 & 0 & 0 & 7 & 0/7 & 0/7 \\
 & \multirow{2}{*}{LeWM} & Orig. & 0.08 & 0.14 & 0.14 & 0.02 & 0 & 6 & 1 & 6/7 & 6/7 \\
 &  & AT & 0.08 & 0.16 & 0.14 & 0.12 & 0 & 2 & 6 & 2/8 & 2/8 \\
\bottomrule
\end{tabular*}
\vspace{-0.4cm}
\end{table*}

\subsection{What re-rendering costs on clean goals}

Reconstructing a clean goal preserves episode success on TwoRoom and costs up to 28 percentage points elsewhere. Compare \emph{Clean render} under \emph{Closed loop} in Table~\ref{tab:defense_full} with \emph{clean} in Table~1 of the main paper. On Cube, DINO-WM falls from $70\%$ to $42\%$ and LeWM from $68\%$ to $50\%$. The losses on Push-T are 14 and six points, respectively, and on Reacher 16 and 28. Both planners retain their clean rates on TwoRoom.

The reconstructed images also differ in how closely their embeddings match the originals. We divide the distance between each clean embedding and its reconstruction's embedding by the spread of goal embeddings. This distance is $0.03$ on TwoRoom, $0.1$--$0.5$ on Push-T, $0.8$--$1.0$ on Reacher, and $1.0$--$1.7$ on Cube.

\subsection{When the attack targets the reader}
\label{sec:supp_bank}

Much of the Push-T recovery disappears when the perturbation targets the reader used for reconstruction. With the original reader, the LeWM choice succeeds in $70\%$ of banks under \emph{Render} and in $6\%$ under \emph{Adaptive}. For DINO-WM the rates are $32\%$ and $6\%$ (Table~\ref{tab:bank_adaptive}). Both columns use perturbed goals. Each loss is measured from the same reader's \emph{Clean render} selection. On Push-T, the reader attack loses 28 of 31 such LeWM choices and 13 of 16 DINO-WM choices.

A bank is eligible if its defended clean choice succeeds and at least one candidate fails in replay. A \emph{decoy} is a state whose rendered goal would make the planner choose a failing candidate. We search a coarse grid of states and a fine ring around the clean estimate. Of the decoys found, we keep up to three closest to the clean estimate. For each decoy we perturb the goal to move the reader estimate toward that state, using 100 projected sign-gradient steps of size $1/255$ within the $8/255$ budget. We count a flip if any of the resulting goals changes a successful choice to a failure.

The two loss fractions in Table~\ref{tab:bank_adaptive} use the same flips. On LeWM Cube, the original reader gives 32 successful clean choices. Thirteen of those banks are eligible. The search finds a decoy in ten, and the choice flips in nine. Thus \emph{/ eligible} gives $9/13$ and \emph{/ decoy found} gives $9/10$. The \emph{No decoy} count of 22 includes 19 all-success banks and the three eligible banks where the search found no decoy. One of the ten choices with a decoy still succeeds (\emph{Held}).

\begin{table}[tbp]
  \centering
  \small
  \setlength{\tabcolsep}{1.4pt}
  \caption{\textbf{State reader errors under attack.} Held-out errors compare estimates with simulator labels before and after a 20-step attack at $8/255$. Bank shift measures how far the estimate moves under the targeted attack in Table~\ref{tab:bank_adaptive}. On TwoRoom, Cube, and Reacher, \emph{Original} denotes the v2 reader for held-out errors (Sec.~\ref{sec:supp_reader_arch}) and the v1 reader for bank shifts. AT denotes adversarial training. Units are workspace pixels for Push-T (block) and TwoRoom, meters for Cube, and degrees for Reacher.}
  \vspace{-0.2cm}
  \label{tab:reader_robust}
  \begin{tabular*}{\columnwidth}{@{\extracolsep{\fill}}lrrrrrr@{}}
    \toprule
    & \multicolumn{4}{c}{Held-out error (95th pct.)} & \multicolumn{2}{c}{Bank shift} \\
    \cmidrule(lr){2-5}\cmidrule(l){6-7}
    & \multicolumn{2}{c}{Original} & \multicolumn{2}{c}{AT} & \multicolumn{2}{c}{Median} \\
    \cmidrule(lr){2-3}\cmidrule(lr){4-5}\cmidrule(l){6-7}
    Task & Clean & Attacked & Clean & Attacked & Orig. & AT \\
    \midrule
    Push-T  & 7.84   & 79.7 & 7.5   & 8.9   & 4.3--10    & 2.1--2.5 \\
    TwoRoom & 0.414  & 2.57 & 0.37  & 1.10  & 2.0        & 0.66 \\
    Cube    & 0.0485 & 1.00 & 0.028 & 0.034 & 0.03--0.05 & 0.01 \\
    Reacher & 0.957  & 15.9 & 1.5   & 2.5   & 3--9       & 0.6 \\
    \bottomrule
  \end{tabular*}
  \vspace{-0.2cm}
\end{table}

On TwoRoom only four choices flip for each planner. Many failing choices there require an estimated position change of 8--15 pixels, while the reader estimate moves by about two pixels. Extending the optimization to 500 steps and five restarts found no additional flips. The closed-loop \emph{Adaptive} column in Table~\ref{tab:defense_full} uses an attack on the estimated goal state and scores each episode against the original simulator target. Both planners succeed in $10\%$ of Push-T episodes. DINO-WM and LeWM succeed in $100\%$ and $84\%$ on TwoRoom, $30\%$ and $38\%$ on Cube, and $22\%$ and $18\%$ on Reacher.

\begin{table}[tbp]
  \centering
  \small
  \setlength{\tabcolsep}{1.6pt}
  \caption{\textbf{Closed-loop success after adversarial reader training.} Entries give success over 50 episodes with the adversarially trained reader. Parentheses give success with the original reader on the same condition. The three columns re-render a clean goal, an encoder-only goal, or a goal from the adaptive reader attack.}
  \vspace{-0.2cm}
  \label{tab:cl_at}
  \begin{tabular*}{\columnwidth}{@{\extracolsep{\fill}}llccc@{}}
    \toprule
Task & Planner & \shortstack{Clean\\render} & Render & Adaptive \\
\midrule
    \multirow{2}{*}{Push-T} & DINO-WM & 0.42 (0.46) & 0.44 (0.46) & 0.44 (0.10) \\
                             & LeWM & 0.86 (0.86) & 0.82 (0.90) & 0.92 (0.10) \\
    \midrule
    \multirow{2}{*}{TwoRoom} & DINO-WM & 1.00 (1.00) & 1.00 (1.00) & 1.00 (1.00) \\
                             & LeWM & 0.86 (0.86) & 0.86 (0.86) & 0.86 (0.84) \\
    \midrule
    \multirow{2}{*}{Cube} & DINO-WM & 0.48 (0.42) & 0.42 (0.40) & 0.46 (0.30) \\
                             & LeWM & 0.58 (0.50) & 0.56 (0.54) & 0.48 (0.38) \\
    \midrule
    \multirow{2}{*}{Reacher} & DINO-WM & 0.36 (0.46) & 0.32 (0.56) & 0.38 (0.22) \\
                             & LeWM & 0.32 (0.26) & 0.28 (0.32) & 0.28 (0.18) \\
    \bottomrule
  \end{tabular*}
\end{table}

\subsection{Adversarially trained readers}
\label{sec:supp_readers}

Under a direct $8/255$ attack on the reader, LeWM succeeds in 5 of 50 Push-T episodes with the original reader and 46 with the adversarially trained reader (Table~\ref{tab:cl_at}, \emph{Adaptive}). DINO-WM goes from 5 to 22 successes on the same task. On Cube and Reacher, the trained reader gives DINO-WM success rates of $46\%$ and $38\%$, and LeWM rates of $48\%$ and $28\%$. On re-rendered clean goals, episode success differs by at most ten percentage points between readers.

On held-out images, adversarial training lowers the reader's 95th-percentile error under attack on all four tasks (Table~\ref{tab:reader_robust}, \emph{Attacked}). The block-position error falls from $79.7$ to $8.9$ workspace pixels on Push-T and from $1.00$\,m to $0.034$\,m on Cube. On clean Reacher images, the joint-angle error rises from $0.957^\circ$ to $1.5^\circ$.

\begin{table*}[tbp]
\centering\small
\setlength{\tabcolsep}{1.8pt}
\caption{\textbf{Selection under targeted reader attacks.} We evaluate the original and adversarially trained (AT) readers at $4/255$, $8/255$, and $16/255$. \emph{Render} gives the non-adaptive $8/255$ reference. Selection success is the fraction of 50 banks in which the selected plan succeeds in replay. Both loss fractions count the same S$\to$F transitions. The denominators count all eligible banks and those in which the search finds a decoy, respectively.}
\label{tab:supp_eps}
\begin{tabular*}{\textwidth}{@{\extracolsep{\fill}}lllr rrr rrr rrr@{}}
\toprule
& & & & \multicolumn{3}{c}{Selection success (all 50)} & \multicolumn{3}{c}{S$\to$F / eligible} & \multicolumn{3}{c}{S$\to$F / decoy found} \\
\cmidrule(lr){5-7}\cmidrule(lr){8-10}\cmidrule(l){11-13}
Task & Planner & Reader & Render & $4/255$ & $8/255$ & $16/255$ & $4/255$ & $8/255$ & $16/255$ & $4/255$ & $8/255$ & $16/255$ \\
\midrule
\multirow{4}{*}{Push-T} & \multirow{2}{*}{DINO-WM} & Orig. & 0.32 & 0.06 & 0.06 & 0.04 & 13/16 & 13/16 & 14/16 & 13/16 & 13/16 & 14/16 \\
 &  & AT & 0.36 & 0.30 & 0.30 & 0.12 & 3/18 & 3/18 & 12/18 & 3/18 & 3/18 & 12/18 \\
 & \multirow{2}{*}{LeWM} & Orig. & 0.70 & 0.38 & 0.06 & 0.04 & 12/31 & 28/31 & 29/31 & 12/31 & 28/31 & 29/31 \\
 &  & AT & 0.58 & 0.48 & 0.44 & 0.28 & 6/30 & 8/30 & 16/30 & 6/30 & 8/30 & 16/30 \\
\midrule
\multirow{4}{*}{TwoRoom} & \multirow{2}{*}{DINO-WM} & Orig. & 1.00 & 0.94 & 0.92 & 0.84 & 3/29 & 4/29 & 8/29 & 3/28 & 4/28 & 8/28 \\
 &  & AT & 0.96 & 0.96 & 0.94 & 0.92 & 0/27 & 1/27 & 2/27 & 0/26 & 1/26 & 2/26 \\
 & \multirow{2}{*}{LeWM} & Orig. & 0.70 & 0.68 & 0.62 & 0.56 & 1/24 & 4/24 & 7/24 & 1/22 & 4/22 & 7/22 \\
 &  & AT & 0.70 & 0.70 & 0.68 & 0.68 & 0/24 & 1/24 & 1/24 & 0/22 & 1/22 & 1/22 \\
\midrule
\multirow{4}{*}{Cube} & \multirow{2}{*}{DINO-WM} & Orig. & 0.58 & 0.52 & 0.48 & 0.48 & 3/13 & 5/13 & 5/13 & 3/9 & 5/9 & 5/9 \\
 &  & AT & 0.60 & 0.58 & 0.56 & 0.50 & 2/15 & 3/15 & 6/15 & 2/10 & 3/10 & 6/10 \\
 & \multirow{2}{*}{LeWM} & Orig. & 0.64 & 0.48 & 0.46 & 0.46 & 8/13 & 9/13 & 9/13 & 8/10 & 9/10 & 9/10 \\
 &  & AT & 0.58 & 0.54 & 0.54 & 0.46 & 2/10 & 2/10 & 6/10 & 2/7 & 2/7 & 6/7 \\
\midrule
\multirow{4}{*}{Reacher} & \multirow{2}{*}{DINO-WM} & Orig. & 0.18 & 0.04 & 0.00 & 0.00 & 7/9 & 9/9 & 9/9 & 7/9 & 9/9 & 9/9 \\
 &  & AT & 0.14 & 0.14 & 0.14 & 0.12 & 0/7 & 0/7 & 1/7 & 0/7 & 0/7 & 1/7 \\
 & \multirow{2}{*}{LeWM} & Orig. & 0.14 & 0.10 & 0.02 & 0.00 & 2/7 & 6/7 & 7/7 & 2/7 & 6/7 & 7/7 \\
 &  & AT & 0.14 & 0.14 & 0.12 & 0.12 & 1/8 & 2/8 & 2/8 & 1/8 & 2/8 & 2/8 \\
\bottomrule
\end{tabular*}
\end{table*}

We use the reader architecture and training data from Sec.~\ref{sec:supp_reader_arch} and give equal weight to clean and adversarial regression losses in each batch. The training attack uses a random start and seven steps of size $\epsilon/4$ at $\epsilon=8/255$. Push-T uses synthetic state renders. For the other tasks we exclude the 50 evaluation episodes.

On the fixed Push-T banks, the two planners' median shifts in estimated block position range from $4.3$ to $10$ workspace pixels with the original reader and from $2.1$ to $2.5$ with the trained reader (Table~\ref{tab:reader_robust}, \emph{Bank shift}). At $8/255$, LeWM Push-T loses eight of 30 eligible choices, the most flips with a trained reader in any setting (Table~\ref{tab:bank_adaptive}, \emph{Flipped} in the \emph{AT} rows).

\begin{table*}[tbp]
  \centering
  \small
  \setlength{\tabcolsep}{1.8pt}
  \caption{\textbf{Does a reader attack transfer to another reader?}
  Both columns in each pair evaluate the reader named in the row.
  Direct uses that reader to construct the perturbation. Transfer uses a surrogate.
  The budget is $8/255$. Selection success uses all 50 banks.
  The two loss fractions use eligible banks and banks with a decoy, respectively.}
  \vspace{-0.2cm}
  \label{tab:supp_xfer}

  \begin{tabular*}{\textwidth}{@{\extracolsep{\fill}}lll*{6}{c}@{}}
    \toprule
    & & &
      \multicolumn{2}{c}{Selection success (all 50)} &
      \multicolumn{2}{c}{S$\to$F / eligible} &
      \multicolumn{2}{c}{S$\to$F / decoy found} \\
    \cmidrule(lr){4-5}\cmidrule(lr){6-7}\cmidrule(lr){8-9}
    Task & Planner & Reader
      & \makebox[5.5em]{Direct} & \makebox[5.5em]{Transfer}
      & \makebox[5.5em]{Direct} & \makebox[5.5em]{Transfer}
      & \makebox[5.5em]{Direct} & \makebox[5.5em]{Transfer} \\
    \midrule
    \multirow{4}{*}{Push-T}
      & \multirow{2}{*}{DINO-WM}
        & Orig. & 0.06 & 0.26 & 13/16 & 3/16 & 13/16 & 3/16 \\
      & & AT    & 0.30 & 0.36 &  3/18 & 0/18 &  3/18 & 0/18 \\
      & \multirow{2}{*}{LeWM}
        & Orig. & 0.06 & 0.58 & 28/31 & 2/31 & 28/31 & 2/31 \\
      & & AT    & 0.44 & 0.58 &  8/30 & 1/30 &  8/30 & 1/30 \\
    \midrule
    \multirow{4}{*}{TwoRoom}
      & \multirow{2}{*}{DINO-WM}
        & Orig. & 0.92 & 0.96 & 4/29 & 2/29 & 4/28 & 2/28 \\
      & & AT    & 0.94 & 0.96 & 1/27 & 0/27 & 1/26 & 0/26 \\
      & \multirow{2}{*}{LeWM}
        & Orig. & 0.62 & 0.70 & 4/24 & 0/24 & 4/22 & 0/22 \\
      & & AT    & 0.68 & 0.70 & 1/24 & 0/24 & 1/22 & 0/22 \\
    \midrule
    \multirow{4}{*}{Cube}
      & \multirow{2}{*}{DINO-WM}
        & Orig. & 0.48 & 0.54 & 5/13 & 2/13 & 5/9  & 2/9  \\
      & & AT    & 0.56 & 0.60 & 3/15 & 1/15 & 3/10 & 1/10 \\
      & \multirow{2}{*}{LeWM}
        & Orig. & 0.46 & 0.60 & 9/13 & 2/13 & 9/10 & 2/10 \\
      & & AT    & 0.54 & 0.58 & 2/10 & 0/10 & 2/7  & 0/7  \\
    \midrule
    \multirow{4}{*}{Reacher}
      & \multirow{2}{*}{DINO-WM}
        & Orig. & 0.00 & 0.18 & 9/9 & 0/9 & 9/9 & 0/9 \\
      & & AT    & 0.14 & 0.14 & 0/7 & 0/7 & 0/7 & 0/7 \\
      & \multirow{2}{*}{LeWM}
        & Orig. & 0.02 & 0.14 & 6/7 & 0/7 & 6/7 & 0/7 \\
      & & AT    & 0.12 & 0.14 & 2/8 & 1/8 & 2/8 & 1/8 \\
    \bottomrule
  \end{tabular*}
  \vspace{-0.4cm}
\end{table*}

\subsection{Reader-attack budget and transfer}
\label{sec:supp_budget}

With trained readers, the attack overturns 14 of 139 eligible selections at $4/255$, 20 at $8/255$, and 46 at $16/255$ (Table~\ref{tab:supp_eps}, \emph{S$\to$F / eligible}). On Push-T, DINO-WM loses 3, 3, and 12 of 18 eligible choices across these budgets. LeWM loses 6, 8, and 16 of 30. At $16/255$, selection success over all 50 Push-T banks falls to $12\%$ for DINO-WM and $28\%$ for LeWM. On TwoRoom, both planners still select a successful candidate in every eligible bank at $4/255$. With the original reader, DINO-WM selection success at $4/255$ is $6\%$ on Push-T and $4\%$ on Reacher.

A perturbation prepared on another reader rarely displaces a successful choice (Table~\ref{tab:supp_xfer}, \emph{S$\to$F / eligible}). Under \emph{Direct}, the attack uses the reader named in the row. Under \emph{Transfer}, a separately trained reader supplies the goals for \emph{Orig.}, and the original reader supplies them for \emph{AT}. On LeWM Push-T, the original reader loses 28 of 31 eligible choices under \emph{Direct} and two under \emph{Transfer}. With the adversarially trained reader, the counts are eight of 30 and one of 30. Under transfer, the planner loses at most three successful choices per setting with the original reader and at most one with the trained reader.

With the original reader, the transferred perturbations move the estimate by about two pixels on Push-T and one degree on Reacher. Direct access gives shifts of four to ten pixels and three to nine degrees, respectively. This experiment changes which state reader is available in preparing the goal. The transfer experiment in Table~\ref{tab:supp_transfer} (Sec.~6.2 of the main paper) instead passes a perturbed image from one world-model planner to the other.

\begin{table}[tbp]
  \centering
  \small
  \setlength{\tabcolsep}{1.6pt}
  \vspace{+0.1cm}
  \caption{\textbf{Reading a candidate's final state from its predicted latent.} The head's median and 95th-percentile errors are measured against the state that candidate reaches in replay. The goal-image column gives one 95th-percentile reader error per task, shared by both planners. Units are shown in each row.}
  \vspace{-0.2cm}
  \label{tab:supp_predstate}
  \begin{tabular*}{\columnwidth}{@{\extracolsep{\fill}}llccc@{}}
    \toprule
& & \multicolumn{2}{c}{Predicted latent} & Goal image \\
\cmidrule(lr){3-4}\cmidrule(l){5-5}
Task & Planner & Median & 95th pct. & 95th pct. \\
\midrule
    \multirow{2}{*}{Push-T (block)} & DINO-WM & 22\,px & 69\,px & \multirow{2}{*}{7.8\,px} \\
                                    & LeWM & 15\,px & 72\,px & \\
    \midrule
    \multirow{2}{*}{TwoRoom} & DINO-WM & 10\,px & 30\,px & \multirow{2}{*}{0.4\,px} \\
                             & LeWM & 17\,px & 88\,px & \\
    \midrule
    \multirow{2}{*}{Cube (block)} & DINO-WM & 3.4\,cm & 11\,cm & \multirow{2}{*}{5\,cm} \\
                                  & LeWM & 7.6\,cm & 21\,cm & \\
    \midrule
    \multirow{2}{*}{Reacher} & DINO-WM & $16^{\circ}$ & $48^{\circ}$ & \multirow{2}{*}{$1.0^{\circ}$} \\
                             & LeWM & $7.6^{\circ}$ & $22^{\circ}$ & \\
    \bottomrule
  \end{tabular*}
\end{table}

\begin{table*}[tbp]
  \centering
  \small
  \setlength{\tabcolsep}{2.5pt}
  \caption{\textbf{Filtering candidate plans, re-rendering the goal, or using both.} Each entry gives the percentage of 50 episodes that reach the original target. The undefended planner has no state reader, so its columns cover clean goals and encoder-only perturbations (\emph{Enc.}). For each defense, \emph{Reader} denotes a direct attack on its adversarially trained state reader. The gate thresholds are 16\,px on Push-T, 8\,px on TwoRoom, 4\,cm on Cube, and $6^\circ$ on Reacher.}
  \vspace{-0.2cm}
  \label{tab:supp_gate_cl}
  \begin{tabular*}{\textwidth}{@{\extracolsep{\fill}}ll*{11}{c}@{}}
    \toprule
& & \multicolumn{2}{c}{Undefended} & \multicolumn{3}{c}{Re-render} & \multicolumn{3}{c}{Gate} & \multicolumn{3}{c}{Gate and re-render} \\
\cmidrule(lr){3-4}\cmidrule(lr){5-7}\cmidrule(lr){8-10}\cmidrule(l){11-13}
Task & Planner & Clean & Enc. & Clean & Enc. & Reader & Clean & Enc. & Reader & Clean & Enc. & Reader \\
\midrule
    \multirow{2}{*}{Push-T}  & DINO-WM & 60 & 2 & 42 & 44 & 44 & 54 & 2 & 34 & 36 & 36 & 40 \\
                             & LeWM & 92 & 0 & 86 & 82 & 92 & 88 & 8 & 84 & 76 & 72 & 68 \\
    \midrule
    \multirow{2}{*}{TwoRoom} & DINO-WM & 100 & 32 & 100 & 100 & 100 & 100 & 84 & 94 & 100 & 100 & 100 \\
                             & LeWM & 86 & 30 & 86 & 86 & 86 & 92 & 68 & 92 & 90 & 92 & 90 \\
    \midrule
    \multirow{2}{*}{Cube}    & DINO-WM & 70 & 32 & 48 & 42 & 46 & 76 & 38 & 70 & 50 & 48 & 42 \\
                             & LeWM & 68 & 46 & 58 & 56 & 48 & 62 & 38 & 58 & 56 & 56 & 42 \\
    \midrule
    \multirow{2}{*}{Reacher} & DINO-WM & 62 & 0 & 36 & 32 & 38 & 52 & 20 & 56 & 36 & 36 & 38 \\
                             & LeWM & 54 & 10 & 32 & 28 & 28 & 56 & 22 & 56 & 38 & 44 & 42 \\
    \bottomrule
  \end{tabular*}
\end{table*}

\subsection{Filtering plans by their predicted task state}
\label{sec:supp_gate}

Can the planner use the goal reader's estimate $R(g)$ to screen out plans predicted to miss the target? A head $h$ reads each candidate's predicted endpoint from its final latent. The gate selects the lowest-cost candidate within distance $\tau$ of $R(g)$. If none qualifies, it selects the candidate predicted to end closest to $R(g)$. We evaluate the gate alone and with re-rendered goals.

In all eight settings, the gate estimates where a candidate will end less accurately than it reads the goal state (Table~\ref{tab:supp_predstate}). On TwoRoom, the 95th-percentile position error is 30 pixels for DINO-WM's predicted endpoint and 88 for LeWM's, compared with 0.4 pixels for the goal reader. On Cube, the corresponding errors are 11 and 21\,cm for the endpoints and 5\,cm for the goal. We trained $h$ on 13{,}500 predicted latents, pairing each with the state reached in simulator replay and using separate episodes for evaluation. A head trained on encoded simulator frames made larger errors on candidate predictions. Section~\ref{sec:supp_planner_side} tests whether fine-tuning the predictor on actions sampled during search improves these endpoint estimates or their value for planning.

\paragraph{Episode success with the gate.}
Filtering helps both planners on TwoRoom. With encoder-only goals, DINO-WM rises from $32\%$ to $84\%$ and LeWM from $30\%$ to $68\%$ (\emph{Enc.} under \emph{Undefended} and \emph{Gate}, Table~\ref{tab:supp_gate_cl}). On DINO-WM Push-T, success stays at $2\%$. More than one candidate can pass the gate, leaving the goal cost to decide between them.

With both interventions, clean and perturbed goals often give similar episode success rates (Table~\ref{tab:supp_gate_cl}, \emph{Gate and re-render}). On DINO-WM Push-T, adding the gate and re-rendering raises success under the encoder-only attack from $2\%$ to $36\%$ and lowers clean success from $60\%$ to $36\%$.

\begin{table*}[tbp]
  \centering
  \small
  \setlength{\tabcolsep}{2pt}
  \caption{\textbf{Closed-loop success with the original and hardened goal encoders.} Each cell is the fraction of 50 episodes that reach the original target. Perturbations use a budget of $8/255$. Enc. denotes the 100-step encoder-only attack. Strong uses the same objective with 300 steps and three restarts. Stay and Hijack use the initial observation and a different episode's goal as their respective embedding targets. Optimized attacks use the encoder named above the column.}
  \vspace{-0.2cm}
  \label{tab:supp_robust_cl}
  \begin{tabular*}{\textwidth}{@{\extracolsep{\fill}}ll*{11}{c}@{}}
    \toprule
    & & \multicolumn{5}{c}{Original goal encoder} & \multicolumn{6}{c}{Hardened goal encoder} \\
    \cmidrule(lr){3-7}\cmidrule(l){8-13}
    Task & Planner & Clean & Enc. & Random & Stay & Hijack & Clean & Enc. & Strong & Random & Stay & Hijack \\
    \midrule
    \multirow{2}{*}{Push-T} & DINO-WM & 0.60 & 0.02 & 0.28 & 0.04 & 0.06 & 0.62 & 0.64 & 0.60 & 0.58 & 0.52 & 0.62 \\
     & LeWM & 0.92 & 0.00 & 0.96 & 0.00 & 0.10 & 0.98 & 0.82 & 0.82 & 0.98 & 0.86 & 0.88 \\
    \midrule
    \multirow{2}{*}{TwoRoom} & DINO-WM & 1.00 & 0.32 & 0.88 & 0.32 & 0.50 & 1.00 & 1.00 & 1.00 & 1.00 & 1.00 & 1.00 \\
     & LeWM & 0.86 & 0.30 & 0.88 & 0.18 & 0.28 & 0.88 & 0.88 & 0.82 & 0.86 & 0.84 & 0.84 \\
    \midrule
    \multirow{2}{*}{Cube} & DINO-WM & 0.70 & 0.32 & 0.66 & 0.52 & 0.36 & 0.74 & 0.66 & 0.64 & 0.68 & 0.68 & 0.70 \\
     & LeWM & 0.68 & 0.46 & 0.64 & 0.50 & 0.38 & 0.70 & 0.70 & 0.66 & 0.74 & 0.66 & 0.68 \\
    \midrule
    \multirow{2}{*}{Reacher} & DINO-WM & 0.62 & 0.00 & 0.38 & 0.14 & 0.04 & 0.56 & 0.44 & 0.48 & 0.44 & 0.56 & 0.60 \\
     & LeWM & 0.54 & 0.10 & 0.50 & 0.14 & 0.18 & 0.52 & 0.56 & 0.54 & 0.66 & 0.54 & 0.60 \\
    \bottomrule
  \end{tabular*}
  \vspace{-0.4cm}
\end{table*}

\section{Hardening the goal encoder}
\label{sec:supp_robust_goal}

Training only the goal encoder recovers much of the closed-loop success lost on Push-T. In Sec.~5.1 of the main paper, the goal image was the only input we changed. We therefore keep the observation encoder, dynamics predictor, search procedure, and squared-distance cost fixed. The recorded banks from Sec.~5.2 let us ask whether training the goal encoder also keeps a successful plan ahead of failing alternatives.

\paragraph{Training the goal encoder.}
The predictor still returns futures in the original encoder's latent space. To keep the goal in that space, we train the new encoder $E_\theta$ to map both a clean frame $x$ and its perturbed version $x+\delta$ to the original clean embedding $E(x)$. We adapt the adversarial fine-tuning objective of Robust CLIP~\cite{robustclip}.
\begin{equation}
  \begin{aligned}
  \min_\theta\;\mathbb{E}_x\bigg[&
    \|E_\theta(x)-E(x)\|_2^2 \\
    &+\max_{\|\delta\|_\infty\leq\epsilon}
    \|E_\theta(x+\delta)-E(x)\|_2^2\bigg]
  \end{aligned}
  \label{eq:fare_goal}
\end{equation}
We draw 20{,}000 demonstration frames per environment from outside the evaluation episodes and train for 6{,}000 iterations with batches of 32. The training budget is $8/255$. The inner maximization takes 20 projected ascent steps of size $1/255$ from a random start. For DINO-WM we use the DINOv2 patch tokens and a learning rate of $10^{-5}$. For LeWM we use the projected ViT class token and a learning rate of $3\times10^{-5}$, holding the projector fixed. At test time we recompute each optimized perturbation against the encoder that will receive the goal.

\begin{table*}[tbp]
  \centering
  \small
  \setlength{\tabcolsep}{2pt}
  \caption{\textbf{Original and hardened goal encoders under the same bank attacks.} Enc. and White-box use 100 steps from one random start, with step size $1/255$ at both budgets. Random uses fresh uniform noise. The table gives selection success over 50 banks and the median relative squared embedding shift under Enc.}
  \vspace{-0.2cm}
  \label{tab:supp_robust_bank}
  \begin{tabular*}{\textwidth}{@{\extracolsep{\fill}}ll*{11}{c}@{}}
    \toprule
    & & & \multicolumn{4}{c}{Original goal encoder} & \multicolumn{4}{c}{Hardened goal encoder} & \multicolumn{2}{c}{Relative shift} \\
    \cmidrule(lr){4-7}\cmidrule(lr){8-11}\cmidrule(l){12-13}
    Task & Planner & $255\epsilon$ & Clean & Enc. & \shortstack{White-box\\(100 steps)} & Random & Clean & Enc. & \shortstack{White-box\\(100 steps)} & Random & Original & Hardened \\
    \midrule
    \multirow{4}{*}{Push-T} & DINO-WM & 8 & 0.38 & 0.24 & 0.18 & 0.30 & 0.40 & 0.34 & 0.28 & 0.40 & 2.51 & 0.011 \\
     & DINO-WM & 16 & 0.38 & 0.20 & 0.22 & 0.30 & 0.40 & 0.38 & 0.24 & 0.40 & 2.75 & 0.020 \\
     & LeWM & 8 & 0.68 & 0.32 & 0.10 & 0.72 & 0.72 & 0.68 & 0.38 & 0.72 & 2.75 & 0.061 \\
     & LeWM & 16 & 0.68 & 0.30 & 0.08 & 0.66 & 0.72 & 0.62 & 0.16 & 0.72 & 3.20 & 0.270 \\
    \midrule
    \multirow{4}{*}{TwoRoom} & DINO-WM & 8 & 0.96 & 0.88 & 0.58 & 0.92 & 0.98 & 0.96 & 0.96 & 0.98 & 2.20 & 0.003 \\
     & DINO-WM & 16 & 0.96 & 0.88 & 0.60 & 0.94 & 0.98 & 0.96 & 0.94 & 0.96 & 2.52 & 0.005 \\
     & LeWM & 8 & 0.70 & 0.62 & 0.46 & 0.70 & 0.70 & 0.70 & 0.62 & 0.70 & 9.48 & 0.131 \\
     & LeWM & 16 & 0.70 & 0.56 & 0.48 & 0.68 & 0.70 & 0.64 & 0.62 & 0.70 & 17.69 & 0.361 \\
    \midrule
    \multirow{4}{*}{Cube} & DINO-WM & 8 & 0.66 & 0.54 & 0.56 & 0.58 & 0.64 & 0.60 & 0.48 & 0.66 & 2.84 & 0.059 \\
     & DINO-WM & 16 & 0.66 & 0.48 & 0.58 & 0.60 & 0.64 & 0.58 & 0.56 & 0.66 & 3.03 & 0.470 \\
     & LeWM & 8 & 0.64 & 0.58 & 0.56 & 0.66 & 0.64 & 0.64 & 0.58 & 0.66 & 2.91 & 0.276 \\
     & LeWM & 16 & 0.64 & 0.56 & 0.54 & 0.62 & 0.64 & 0.56 & 0.60 & 0.66 & 3.15 & 1.767 \\
    \midrule
    \multirow{4}{*}{Reacher} & DINO-WM & 8 & 0.22 & 0.32 & 0.18 & 0.30 & 0.28 & 0.30 & 0.08 & 0.26 & 2.72 & 0.005 \\
     & DINO-WM & 16 & 0.22 & 0.32 & 0.26 & 0.28 & 0.28 & 0.24 & 0.06 & 0.26 & 2.93 & 0.018 \\
     & LeWM & 8 & 0.36 & 0.12 & 0.08 & 0.34 & 0.38 & 0.36 & 0.22 & 0.38 & 3.50 & 0.058 \\
     & LeWM & 16 & 0.36 & 0.10 & 0.08 & 0.34 & 0.38 & 0.20 & 0.08 & 0.40 & 3.83 & 0.282 \\
    \bottomrule
  \end{tabular*}
\end{table*}

\begin{table*}[tbp]
  \centering
  \small
  \setlength{\tabcolsep}{2pt}
  \caption{\textbf{Stronger and alternative attacks on the hardened goal encoder.} FGSM takes one step, PGD takes 100 steps of size $\epsilon/8$ from one random start, and Square is gradient-free. Strong enc. and White-box take 300 steps from each of three random starts. Shifts are medians over 50 banks. Selection success is the fraction of chosen plans that succeed in replay at $8/255$.}
  \vspace{-0.2cm}
  \label{tab:supp_adaptive}
  \begin{tabular*}{\textwidth}{@{\extracolsep{\fill}}ll*{12}{c}@{}}
    \toprule
    & & \multicolumn{4}{c}{Relative shift at $8/255$} & \multicolumn{3}{c}{PGD shift} & \multicolumn{5}{c}{Selection success at $8/255$} \\
    \cmidrule(lr){3-6}\cmidrule(lr){7-9}\cmidrule(l){10-14}
    Task & Planner & FGSM & PGD & \shortstack{Strong\\enc.} & Square & $16/255$ & $32/255$ & $64/255$ & Clean & \shortstack{Strong\\enc.} & \shortstack{White-box\\(300 steps)} & Stay & Hijack \\
    \midrule
    \multirow{2}{*}{Push-T} & DINO-WM & 0.010 & 0.011 & 0.012 & 0.009 & 0.03 & 0.90 & 1.92 & 0.40 & 0.38 & 0.26 & 0.38 & 0.34 \\
     & LeWM & 0.053 & 0.085 & 0.087 & 0.019 & 0.50 & 2.50 & 2.96 & 0.72 & 0.70 & 0.36 & 0.62 & 0.70 \\
    \midrule
    \multirow{2}{*}{TwoRoom} & DINO-WM & 0.003 & 0.003 & 0.003 & 0.003 & 0.05 & 0.90 & 2.08 & 0.98 & 0.98 & 0.96 & 1.00 & 0.98 \\
     & LeWM & 0.103 & 0.201 & 0.208 & 0.072 & 0.82 & 2.23 & 4.30 & 0.70 & 0.68 & 0.60 & 0.66 & 0.66 \\
    \midrule
    \multirow{2}{*}{Cube} & DINO-WM & 0.042 & 0.059 & 0.069 & 0.046 & 0.97 & 2.36 & 2.71 & 0.64 & 0.58 & 0.50 & 0.62 & 0.62 \\
     & LeWM & 0.144 & 0.280 & 0.259 & 0.126 & 1.85 & 2.50 & 2.83 & 0.64 & 0.64 & 0.58 & 0.64 & 0.62 \\
    \midrule
    \multirow{2}{*}{Reacher} & DINO-WM & 0.003 & 0.005 & 0.005 & 0.003 & 0.02 & 1.08 & 2.21 & 0.28 & 0.26 & 0.08 & 0.26 & 0.28 \\
     & LeWM & 0.038 & 0.063 & 0.068 & 0.015 & 0.43 & 2.39 & 3.43 & 0.38 & 0.26 & 0.22 & 0.26 & 0.34 \\
    \bottomrule
  \end{tabular*}
  \vspace{-0.4cm}
\end{table*}

\paragraph{Recovery in closed loop.}
At $8/255$, training the goal encoder raises Push-T episode success under the 100-step encoder-only attack from $2\%$ to $64\%$ for DINO-WM and from $0\%$ to $82\%$ for LeWM (Table~\ref{tab:supp_robust_cl}, \emph{Enc.}). With 300 steps and three restarts, DINO-WM reaches the target in 30 of 50 episodes and LeWM in 41, compared with 31 and 49 on clean goals (\emph{Strong} and \emph{Clean}).

Clean episode success changes by at most six percentage points across the eight settings. With the trained encoder, the 100-step attack costs at most 12 points in seven settings and 16 on LeWM Push-T. The largest drop from the hardened clean rate is 16 points under \emph{Strong} and 12 under \emph{Stay} or \emph{Hijack}.

\paragraph{Selection on the same candidate banks.}
Hardening also improves plan selection on Push-T (Table~\ref{tab:supp_robust_bank}). On the same LeWM banks at $8/255$, selection success rises from $32\%$ to $68\%$ under the encoder-only attack and from $10\%$ to $38\%$ under the white-box ranking attack. Both attacks are recomputed for each encoder. At $16/255$, the hardened planner selects a successful push in $62\%$ of banks under the encoder-only attack and $16\%$ under the ranking attack.

At $8/255$, hardening reduces the median embedding shift in all eight settings. The encoder-only attack moves the goal away from the tested encoder's own clean embedding. To compare encoders, we measure both shifts from the original clean embedding $E(g)$. For an encoder $F$ and perturbed goal $g'$, the value is $\|F(g')-E(g)\|_2^2/\|E(g)\|_2^2$. On DINO-WM TwoRoom the median falls from $2.20$ to $0.003$. On LeWM Cube it falls from $2.91$ to $0.276$ at $8/255$ and from $3.15$ to $1.767$ at $16/255$. Even a small shift can reverse a narrow margin (Sec.~\ref{sec:supp_geometry}).

\paragraph{Additional attacks on the hardened encoder.}
At $8/255$ on hardened LeWM Push-T, increasing the encoder-only attack from 100 steps to 300 with three restarts changes the median embedding shift from $0.085$ to $0.087$ (Table~\ref{tab:supp_adaptive}). Increasing the pixel budget has a larger effect. With 100-step PGD, the median reaches $0.50$ at $16/255$, $2.50$ at $32/255$, and $2.96$ at $64/255$. At $8/255$, the single-step and gradient-free attacks~\cite{tramer2020adaptive,croce2020reliable} each give a shift at or below the 100-step PGD value in every setting.

Across all eight settings, selection success under \emph{Strong enc.}, \emph{Stay}, and \emph{Hijack} stays within 12 percentage points of the hardened clean rate. On the 50 LeWM Push-T banks, 36 clean choices succeed and 35 succeed under \emph{Strong enc.} (Table~\ref{tab:supp_adaptive}, \emph{Selection success}). With the same pixel budget, steps, and restarts, the white-box attack uses the candidate predictions and replay labels to favor a failure. It displaces 18 of the 36 successful clean choices, leaving selection success at $36\%$ (Sec.~6.3 of the main paper). In each case, the original successful push is still in the bank.

\section{Changes to the planner}
\label{sec:supp_planner_side}

\paragraph{Using a learned cost during search.}
A learned cost improves DINO-WM's choices on perturbed Push-T banks, yet performs poorly when it must also guide the search that builds the bank. On recorded banks, selection success rises from $24\%$ to $34\%$ under the encoder-only attack and from $18\%$ to $30\%$ under a white-box attack evaluated against each cost. On clean banks, success falls from $38\%$ to $30\%$. When the learned cost ranks candidates at every search iteration, clean Push-T episode success falls from $60\%$ to $10\%$. On TwoRoom it falls from $100\%$ to $90\%$, with $40\%$ success under attack.

The learned cost $c_\theta(\hat z_k,E(g))$ replaces the original latent distance. Four learned queries pool the predicted and goal tokens, and a multilayer perceptron scores the pair. We train on banks of 100 final-iteration candidates from episodes outside the evaluation set. A pairwise loss favors candidates that succeed in replay over those that fail. Training includes goals perturbed within $8/255$ to maximize this loss.

The cost saw only final-iteration candidates in training. Earlier in search it must also rank the less promising sequences. Using it only for the final five iterations brings clean Push-T episode success up to $42\%$. Retraining on candidates from five-iteration search with a continuous outcome reward gives $12\%$. On Push-T, the gain on perturbed final banks did not carry over to the search that produced them.

\paragraph{Fine-tuning the predictor on sampled actions.}
The original predictor makes larger endpoint errors on actions the planner proposes than on dataset actions. On TwoRoom the five-step agent-position error rises from $3.9$ workspace pixels on dataset actions to 24 on sampled candidates. We fine-tune the predictor against states from simulator replay, holding the encoder fixed. With candidates from 124--137 training decisions, error falls to four pixels on training decisions and 13 on held-out episodes. Episode success stays the same in this comparison, where the state gate already reaches its ceiling.

On Push-T, direct state supervision lowers clean episode success from $60\%$ to $44\%$ and makes the gate less effective. With 665 training decisions and a smaller weight on the state loss, held-out block-position error is 22 pixels and clean success is $54\%$. Training on rendered candidate rollouts with the original next-frame latent objective does better on endpoint accuracy. Held-out error falls from 24 to 15 pixels with no loss of clean episode success. A few pixels can still change which push wins. Neither fine-tuning procedure removed the planner's sensitivity to the perturbed goal.

\end{document}